\documentclass[10pt,letterpaper,twocolumn]{article}
\usepackage[T1]{fontenc}
\usepackage[utf8]{inputenc}
\usepackage{mathptmx}
\usepackage[scaled=.9]{helvet}
\usepackage{graphicx,xcolor}
\usepackage[letterpaper,textwidth=7.05in,top=.76in,bottom=.83in,headheight=14pt,headsep=12pt,footskip=27pt]{geometry}
\usepackage{microtype,booktabs,tabularx,array,caption,titlesec,fancyhdr,tikz}
\usepackage{amsmath}
\usepackage{xurl}
\usepackage[bookmarksnumbered=true,bookmarksopen=false,colorlinks=true,allcolors=teal,pdfdisplaydoctitle=true,breaklinks]{hyperref}
\input{glyphtounicode}
\definecolor{teal}{HTML}{006069}
\definecolor{ink}{HTML}{203647}
\definecolor{muted}{HTML}{52636E}
\definecolor{line}{HTML}{B6C7CA}
\definecolor{shade}{HTML}{F1F5F5}
\newcommand{\papertitle}{CPGLM: An Agentic Workflow for Drafting Clinical Practice Guidelines with Minimally Important Difference Context}
\hypersetup{pdftitle={\papertitle},pdfauthor={Xuan Zhong Feng, Keying Lyu, Anas H. Alzahrani},pdfsubject={Clinical practice guideline drafting and retrospective evaluation of automated checks}}
\renewcommand\thesection{\Roman{section}}
\renewcommand\thesubsection{\Alph{subsection}}
\renewcommand\thesubsubsection{\alph{subsubsection}}

\titleformat{\section}{\centering\scshape\large\color{ink}}{\thesection.}{.48em}{}
\titleformat{\subsection}{\normalfont\itshape\fontsize{10.7}{12.4}\selectfont}{\thesubsection.}{.45em}{}
\titleformat{\subsubsection}[runin]{\itshape}{\thesubsubsection)}{.35em}{}[.]
\titlespacing*{\section}{0pt}{10pt plus 2pt minus 2pt}{5pt}
\titlespacing*{\subsection}{0pt}{8pt plus 1pt minus 1pt}{3pt}
\titlespacing{\subsubsection}{1em}{3pt}{.38em}
\newcommand{\tstyle}{\centering\fontsize{8.25}{9.9}\selectfont\renewcommand{\arraystretch}{1.12}\setlength{\tabcolsep}{2.2pt}}
\newcommand{\tnote}[1]{\par\vspace{3pt}\noindent\begin{minipage}{\linewidth}\fontsize{8.2}{9.5}\selectfont\raggedright #1\end{minipage}}
\newcommand{\doi}[1]{\href{https://doi.org/#1}{doi:\nolinkurl{#1}}}
\newcommand{\lead}[1]{\par\noindent\textit{#1}\enspace}
\newcommand{\running}{Guideline drafting and review}
\begin{document}
\pdfbookmark[0]{CPGLM}{paper}
\twocolumn[{\centering
{\fontsize{21.7}{24.4}\selectfont CPGLM: An Agentic Workflow for Drafting\\Clinical Practice Guidelines with Minimally\\Important Difference Context\par}\vspace{11pt}
{\large Xuan Zhong Feng\textsuperscript{1}, Keying Lyu\textsuperscript{1}, and Anas H. Alzahrani\textsuperscript{2}\par}\vspace{4pt}
\textsuperscript{1}Department of Population Health Sciences, Weill Cornell Medicine, New York, NY, USA\\
\textsuperscript{2}King Abdulaziz University, Jeddah, Saudi Arabia\\
Corresponding author\quad\href{mailto:ahalzhrani@kau.edu.sa}{ahalzhrani@kau.edu.sa}\par\vspace{14pt}}]
{\small\noindent\textbf{\textit{Abstract}---Clinical practice guidelines require repeated evidence retrieval, screening, appraisal, synthesis, recommendation formulation, and document preparation. These steps are labor-intensive, slow to update as new evidence emerges, and prone to uneven evidence summaries when many outcomes must be considered together. Large language models may reduce drafting burden, but unconstrained generation is poorly suited for guideline development because black-box outputs can hallucinate, obscure the link between evidence and recommendations, and make the reasoning behind generated text difficult to verify. To address these problems, we present CPGLM, a model-independent, agentic prototype for rapid clinical practice guideline drafting. CPGLM connects a search guided by population, intervention, comparator and outcomes (PICO) with a guideline generation pipeline that extracts structured trial evidence from the retrieved studies, derives GRADE-style outcome profiles, identifies minimally important difference (MID) and responder threshold context, constructs Evidence-to-Decision records, drafts recommendations, and performs quality review before rendering a guideline. The design separates deterministic clinical logic from language model tasks. Rules determine recommendation strength, outcome grouping, and traceability checks, whereas the language model supports extraction, narrative annotation, recommendation prose, and adversarial review. Across six tasks and eight model configurations, the benchmark reported mean check pass rates of 100\% for evidence-to-recommendation consistency and 28.2\% for MID use. A separate retrospective audit of 11 archived outputs found that all 16 numeric threshold records linked to decision records, but only five linked to a recommendation. No reference conclusion was available for comparing recommendation direction in those 11 outputs. These results demonstrate the feasibility of an auditable drafting workflow and identify checks that still require expert interpretation.}\par}

\section{Introduction}

Clinical practice guidelines (CPGs) translate research evidence into recommendations for clinicians, patients, payers, and health systems. High-quality guidelines require a transparent relationship between clinical questions, search strategies, study selection, evidence appraisal, values and preferences, resource considerations, and final recommendation wording~\cite{r1,r2}. In practice, this process is slow and expensive. Guideline teams must search large bibliographic databases, screen candidate records, extract structured findings from eligible studies, appraise certainty, deliberate across competing outcomes, and produce documents that remain interpretable to end users. The delay between evidence generation and guideline dissemination can reduce clinical usefulness, particularly in fields where trial evidence and therapeutic options evolve quickly.

\subsection{Related Studies and Current Challenges}

Large language models (LLMs) have expanded automation beyond classification and extraction toward more flexible evidence synthesis and clinical writing. Medical LLMs can produce fluent clinical summaries, but published evaluations also report factual errors, incomplete reasoning, and the need for careful human evaluation in safety-critical settings~\cite{r3,r4}. In guideline development, these risks are amplified because trustworthy automation must let developers verify the evidence basis and exercise human judgment before recommendations are published~\cite{r5}. Recent Guidelines International Network principles similarly emphasize transparency, credibility, accountability, and evaluation for AI use in guideline work~\cite{r6}. Recent systems such as TrialMind and Quicker show that LLMs can participate in multi-step clinical evidence synthesis and recommendation workflows~\cite{r7,r8}, but the central challenge remains exposing how source evidence, certainty judgments, clinical-meaningfulness thresholds, decision context, and final wording are connected.

Existing automation also remains fragmented across the guideline development pathway. Prior work on systematic review automation has emphasized the need for interoperable components, audit trails, rigorous evaluation, and toolchains that can support more than isolated review tasks~\cite{r9}. High-precision information retrieval can support rapid guideline updates by identifying candidate evidence more efficiently~\cite{r10}. AI-assisted literature review tools increasingly support search, deduplication, screening, and data extraction~\cite{r11}. Automated trial tabulation demonstrates the value of converting published randomized controlled trial (RCT) result sentences into structured evidence-table entries~\cite{r12}. These methods address important upstream evidence review tasks, but they generally stop before guideline-level evidence appraisal, clinical meaningfulness interpretation, Evidence-to-Decision reasoning, recommendation drafting, and final document assembly.

Additionally, CPGs require methodological judgments that go beyond extracted findings. Recommendations should consider whether effects are meaningful to patients, as reflected in MID concepts~\cite{r13}, and should connect evidence to action through transparent certainty and decision-context judgments, as formalized by the Grading of Recommendations Assessment, Development and Evaluation (GRADE) and Evidence-to-Decision frameworks~\cite{r14,r15}. Together, this literature suggests that automated CPG drafting requires an auditable workflow.

\subsection{CPGLM}

To address these shortcomings, we introduce CPGLM, a multi-agent prototype for rapid clinical practice guideline drafting. The main contribution of CPGLM is an end-to-end workflow that connects the major stages of CPG development within a single auditable pipeline. Its stages include PICO-guided literature search and screening, source-grounded evidence extraction, GRADE-style outcome profiling, MID and responder threshold identification, Evidence-to-Decision construction, recommendation drafting, post-generation review, and PDF rendering. CPGLM assigns these stages to specialized agents and structured rules. LLMs assist stages that require interpretation of unstructured text and controlled clinical prose, while deterministic code preserves the logic of evidence profiling, recommendation strength, traceability checks, and document assembly. By organizing the workflow around explicit intermediate artifacts, the architecture preserves a traceable record of how evidence is transformed into recommendations and creates natural checkpoints for inspection, correction, and revision. Sections~II--V describe the original workflow and benchmark. Section~\ref{sec:audit} examines what the automated checks measured in a separate archive.

\section{Methods}

\begin{figure*}[t]
\centering
\includegraphics[width=.975\textwidth]{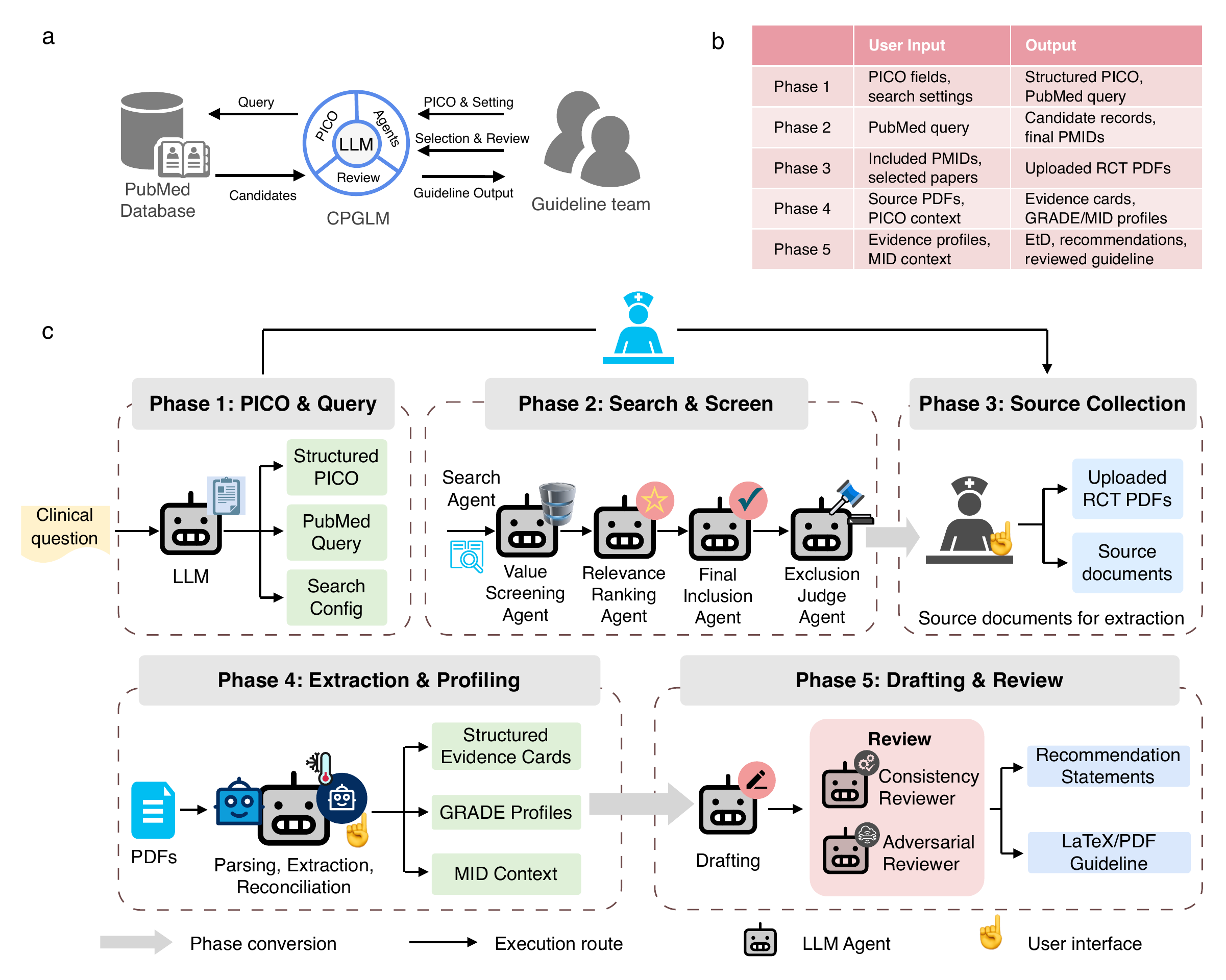}
\caption{Study design and workflow for CPGLM. (a) High-level interaction among the PubMed database, CPGLM, and the guideline team, showing how PICO settings and review decisions drive query generation, candidate retrieval, and guideline output. (b) Phase-level inputs and outputs for the five-stage workflow encompassing PICO/query formulation, search and screening, source collection, evidence extraction and profiling, and drafting with review. (c) Detailed execution path showing LLM agents and user checkpoints from the clinical question through PubMed search, staged screening, source PDF upload, evidence-card extraction, GRADE/MID profiling, recommendation drafting, consistency and adversarial review, and LaTeX/PDF guideline generation.}\label{fig:workflow}
\end{figure*}

CPGLM comprises three connected components. These are a literature search pipeline, a guideline generation pipeline, and a browser-based interface that coordinates them. The search pipeline takes a PICO question and returns a screened list of candidate randomized trials from PubMed. The generation pipeline takes the corresponding studies and renders a guideline. The web application provides a guided flow for PICO entry, query review, screening, upload of included studies, progress monitoring, and inspection of output files. The overall workflow and phase-level inputs and outputs are shown in Fig.~\ref{fig:workflow}.

\subsection{Literature Search}

The search workflow starts from structured PICO fields and builds an editable PubMed query combining population, intervention, and comparator. The system then retrieves randomized controlled trial records and metadata as candidates. Four staged agents then reduce the candidate set. The \emph{value-screen agent} labels each candidate valuable, maybe, or not valuable from its title, abstract, publication type, trial terms, and lexical overlap with the question. The \emph{relevance ranker} ranks the surviving records and shortens the list to a user-defined maximum. The \emph{inclusion screen} examines the shortlist and decides whether each record is suitable evidence for the question. The \emph{exclusion judge} then removes residual false positives, including retracted records, protocols, reviews, and other non-primary articles. Each agent uses a structured LLM prompt. The output is a list of PubMed identifiers (PMIDs) with a screening audit table and the bibliographic metadata later consumed by the generation pipeline.

\subsection{Guideline Generation}

\subsubsection{Evidence Extraction}

Generation begins after the user selects the studies to include from the screened candidate list. For each study, the system creates an evidence card, extracts full text, and runs a three-temperature ensemble at 0.1, 0.5, and 0.9 with the same prompt to improve recall. An aggregation call merges the three candidates into one card, treating the source text as ground truth when fields conflict. A verification call then checks whether key extracted claims are supported by verbatim quotes located in the source text. In case of failures, its feedback is injected into the next extraction round. The loop runs up to three rounds and keeps the last merged card even if verification never passes. Each card records the title, study design, population, intervention, comparator, outcomes, efficacy and harm findings, sample size, follow-up, risk-of-bias signals, limitations, effect estimates with confidence intervals, per-outcome structured estimates, extraction metadata, and supporting quotes.

\subsubsection{GRADE-Style Outcome Profiling}

After extraction, outcomes are grouped into profiles, with synonymous labels merged. Each profile is rated for certainty across the five GRADE domains, including risk of bias, inconsistency, indirectness, imprecision, and publication bias, yielding a label of high, moderate, low, or very low. Randomized trials start at high certainty and are downgraded for domain concerns. The prototype applies a significance rule. An effect whose confidence interval crosses the null, or an outcome with no reported estimate, cannot reach high or moderate certainty. Each outcome is also tagged by importance, critical or important, so that recommendation logic can prioritize outcomes that matter to patients over surrogate or biomarker measures.

Certainty and importance are computed deterministically, so the same input fields yield the same ratings across models. The LLM contributes only a short narrative explaining each rating, constrained to agree with the assigned label.

\subsubsection{MID Context Extraction and Derivation}

CPGLM surfaces patient-important thresholds so that reviewers can judge whether a statistically detectable effect is also clinically meaningful. A deterministic harvester first scans the evidence for explicitly stated thresholds, including minimal important differences, responder definitions, and similar “clinically meaningful” statements, across any type of outcome, with the aim of recording only thresholds stated in the source. The LLM agent is instructed to select a single threshold per outcome from these candidates, prefer directly reported values and never substitute the observed treatment effect. The thresholds provide context for clinical meaningfulness alongside GRADE certainty. Their validity requires separate assessment. We therefore treat the component as preliminary.

\subsubsection{Evidence-to-Decision Construction}

The Evidence-to-Decision (EtD) stage converts outcome profiles into decision records that connect evidence to recommendations. Outcomes are grouped into clinically meaningful clusters, with patient experience outcomes kept distinct from measurement-based outcomes, so each recommendation reflects the relevant benefit-harm judgment for that outcome. For each cluster, the EtD builder records the standard GRADE decision factors, including benefits and harms, certainty, values and preferences, resource use, equity, acceptability, feasibility, and the overall balance of effects~\cite{r15,r16}.

\subsubsection{Recommendation Drafting}

The strength and direction of each recommendation are determined deterministically before any text is written. A recommendation is strong only when a critical outcome carries at least moderate certainty, and the evidence shows a clear net benefit or harm with no major barriers. Otherwise, the recommendation is conditional. The LLM then drafts the recommendation statement, rationale, benefit–harm summary, and implementation notes. The LLM receives the strength and direction as fixed inputs, to avoid strengthening the recommendation beyond what the evidence supports.

\subsubsection{Guideline Writing and Document Assembly}

Finally, CPGLM assembles the guideline document. A \LaTeX{} template is provided so the LLM only has to fill in each section with evidence and statistics retrieved from previous steps with citation. Sections are generated sequentially to minimize the chance of hallucination due to an overflowing context window.

\subsubsection{Post-Generation Review}

A final review agent inspects the draft and attempts to repair it. It checks the concerns of a human guideline reviewer, including the consistency between the population and scope, recommendations and evidence, and GRADE labels. Deterministic defects are corrected automatically over a short repair loop. Two further LLM passes act as advisory readers. The first consistency pass looks for contradictions and unsupported citations, and the second adversarial pass challenges overconfident claims, omitted harms, and untraceable numbers. The run then marks the generated guideline as “needs human review” whenever a critical problem remains unresolved.

\subsection{Evaluation}

\subsubsection{Metric Rationale}

We designed a deterministic pre-screen for guideline drafts. We describe the intended checks here and examine their implementation in the earlier archive in Section~\ref{sec:audit}. Lexical overlap metrics are poorly aligned with guideline quality because two recommendations can be worded differently while preserving the same clinical meaning, and a fluent draft can still contain unsafe evidence-to-recommendation errors. The metric therefore scores whether the generated artifacts preserve the core methodological obligations of guideline development, including correct clinical scope, traceable evidence, faithful outcome data, plausible GRADE judgments, patient-important meaningfulness context, and consistency between evidence and recommendations.

\subsubsection{Evaluation Inputs}

The metric combines two types of checks. Reference-free checks evaluate properties that should be verifiable from the CPGLM run itself, including citation integrity, quote grounding, numeric provenance, internal consistency between recommendation direction and confidence intervals, and use of MID context. Reference-based checks compare the generated guideline with a compact reference derived from the corresponding Cochrane review. This reference records the fields needed for scoring, including the population class, PICO fields, outcome coverage, certainty ratings, and conclusion direction. This design limits manual review to items that need external knowledge while allowing provenance and consistency problems to be checked directly from the generated artifacts.

\subsubsection{Provenance and Scope}

This component evaluates whether the guideline remains within the intended clinical scope and cites only available evidence. It checks the population class against the gold standard, compares intervention and comparator fields against the PICO definition, and verifies that cited references correspond to included studies. Target population mismatch is treated as a critical failure because it can make a recommendation clinically inapplicable and misleading.

\subsubsection{Evidence-to-Recommendation Consistency}

This component evaluates whether recommendations follow from the evidence. It compares the generated recommendation with the reference conclusion when available and checks whether the direction and strength of the recommendation are consistent with the reported certainty and effect estimates. A recommendation that points in the opposite direction of the reference conclusion, or that clearly contradicts its own evidence summary, is treated as a critical failure.

\subsubsection{Outcome Data Fidelity}

This component evaluates whether outcome claims are grounded in the source evidence. It verifies that evidence card quotes can be located in the source text, checks whether numeric estimates in the GRADE profiles are traceable to quotes from contributing studies, flags suspicious reuse of the same estimate across multiple outcomes, and compares predicted outcome coverage with the gold standard. Missing a critical gold standard outcome is treated as a major failure because it can alter the benefit-harm judgment.

\subsubsection{GRADE Concordance}

This component evaluates whether predicted certainty labels match the gold standard ratings for the same outcomes. The score rewards exact matches and gives partial credit when the predicted rating is close to the reference rating, using a zero-to-one transformation of quadratic-weighted Cohen’s kappa. Over-rating an outcome by two or more certainty levels is treated as a major failure, while smaller disagreements are retained as minor findings so that the score reflects both exactness and magnitude of error.

\subsubsection{MID and Meaningfulness}

This component aims to assess whether the draft connects effect estimates to clinically meaningful change. The intended criteria are identification of an MID or responder threshold for patient-important outcomes and use of that threshold in the recommendation or EtD text to interpret the effect size. A threshold that is identified but not discussed is treated as a minor failure, and a patient-important continuous outcome with no meaningfulness context is treated as a major failure.

\subsubsection{Scoring and Disposition}

Section scores are computed as the mean of non-missing checks within each component. The combined score is a weighted mean across five domains. The domains and weights are provenance and scope (0.20), evidence-to-recommendation consistency (0.25), outcome data fidelity (0.25), GRADE concordance (0.20), and MID or meaningfulness (0.10). A draft is marked “accept” only when no critical or major findings are present and the combined score is at least 0.85. It is marked “revise” when there are no critical findings and the score is at least 0.60 and it does not qualify for acceptance. Otherwise it is marked “reject.” Any critical finding caps the score at 0.40, prevents an accept disposition, and flags the draft as needing human review.

\section{Results}

\subsection{Benchmark Setup}

We evaluated CPGLM across six guideline-generation tasks with eight LLM configurations. Each run used the same deterministic workflow and was scored by the same evaluation harness described in the previous section. Reference-based checks used Cochrane-derived gold drafts, so findings that depend on the reference should be interpreted as provisional. Tables~\ref{tab:domain}--\ref{tab:models} preserve the benchmark results as reported. Section~\ref{sec:audit} examines their denominators separately.

\subsection{Workflow Artifact Generation}

Across the benchmark, CPGLM successfully generated the intended intermediate artifacts for each guideline-generation task, including evidence cards, GRADE-style outcome profiles, MID or responder-threshold records, Evidence-to-Decision records, recommendation records, review reports, and rendered guideline documents. The artifact chain appeared across model configurations, suggesting that the workflow architecture accounts for the common structure. These results support the feasibility of treating guideline drafting as an artifact-based pipeline.

\begin{table}[!t]
\tstyle
\caption{Model-averaged evaluation outcomes by review domain.}\label{tab:domain}
\begin{tabular*}{\linewidth}{@{\extracolsep{\fill}}lrr@{}}
\toprule
Evaluation domain & \shortstack[r]{Mean section\\score} & \shortstack[r]{Mean check\\pass rate}\\
\midrule
Provenance and scope & 0.753 & 0.714\\
EtD consistency & 1.000 & 1.000\\
Outcome data fidelity & 0.664 & 0.624\\
GRADE verification & 0.890 & 0.821\\
MID / clinical meaningfulness & 0.713 & 0.282\\
\bottomrule
\end{tabular*}
\end{table}
\begin{table}[!t]
\tstyle
\caption{Reviewer form outcomes across benchmark runs.}\label{tab:review}
\begin{tabular*}{\linewidth}{@{\extracolsep{\fill}}lrrr@{}}
\toprule
Reviewer check & Pass & \shortstack[r]{Needs\\review} & \shortstack[r]{Not\\applicable}\\
\midrule
Population / scope consistency & 0.667 & 0.256 & 0.077\\
Intervention/comparator match PICO & 0.436 & 0.564 & 0.000\\
Citation integrity & 1.000 & 0.000 & 0.000\\
Internal direction / CI consistency & 1.000 & 0.000 & 0.000\\
Extraction quotes verifiable in source & 0.897 & 0.103 & 0.000\\
Effect estimates traceable to source & 0.897 & 0.000 & 0.103\\
GRADE certainty & 0.872 & 0.128 & 0.000\\
MID / responder thresholds applied & 0.282 & 0.718 & 0.000\\
\bottomrule
\end{tabular*}
\end{table}
\begin{table*}[!t]
\tstyle\fontsize{9.2}{10.8}\selectfont
\caption{Model-level evaluation matrix. Values are mean section scores across available benchmark runs for each model.}\label{tab:models}
\begin{tabular*}{\linewidth}{@{\extracolsep{\fill}}lrrrrrrr@{}}
\toprule
Model & Runs & Scope & E2R & Fidelity & GRADE & MID & Combined\\
\midrule
devstral-small-2 24b & 6 & 0.710 & 1.000 & 0.672 & 0.617 & 0.733 & 0.655\\
gemma3 27b & 4 & 0.750 & 1.000 & 0.670 & 1.000 & 0.700 & 0.733\\
gemma4 31b & 6 & 0.665 & 1.000 & 0.702 & 0.917 & 0.733 & 0.683\\
gpt-oss 120b & 5 & 0.706 & 1.000 & 0.660 & 0.900 & 0.680 & 0.654\\
gpt-oss 20b & 5 & 0.826 & 1.000 & 0.726 & 0.900 & 0.760 & 0.754\\
ministral-3 14b & 5 & 0.706 & 1.000 & 0.608 & 1.000 & 0.680 & 0.660\\
nemotron-3-nano 30b & 3 & 0.623 & 1.000 & 0.557 & 1.000 & 0.600 & 0.653\\
qwen3-coder-next & 6 & 0.910 & 1.000 & 0.658 & 0.917 & 0.733 & 0.853\\
\bottomrule
\end{tabular*}
\tnote{Scope denotes provenance and scope. E2R denotes evidence-to-recommendation consistency, labelled EtD consistency in Table~\ref{tab:domain}. Fidelity denotes outcome data fidelity. The combined score incorporates the critical-finding cap at the run level.}
\end{table*}

\subsection{Evaluation Outcomes}

Model-averaged evaluation scores showed that the strongest component was evidence-to-recommendation consistency, which passed across the benchmark (Table~\ref{tab:domain}). The mean check pass rate represents the proportion of individual checks within each domain that passed, excluding checks marked not applicable. The reviewer form score distribution in Table~\ref{tab:review} further shows how individual review criteria were distributed. GRADE verification was also relatively high, while provenance and scope, outcome data fidelity, and MID use showed more variable performance. Model-level performance is summarized in Table~\ref{tab:models}. We interpreted the lower MID pass rate as a sign that generated threshold records did not consistently inform recommendation prose. Overall, these results indicate that CPGLM can retrieve, structure, and preserve guideline-relevant information, but production-level guidelines still require human verification. The value of the workflow is that it detects internal deficiencies, attempts repair when possible, and reports unresolved issues for human review, giving reviewers a guided audit trail.

\section{Discussion}

The benchmark suggests that CPGLM’s strongest performance is in preserving the internal logic between evidence summaries and recommendations. Across runs, the evidence-to-recommendation checks performed best, indicating that deterministic rules for recommendation direction, strength, and consistency may help limit hallucination. The benchmark did not directly measure hallucination rates. GRADE-related checks were also relatively strong, although certainty assessment remains a methodological judgment that requires expert confirmation. Weaker performance appeared in provenance and scope, outcome data fidelity, and MID discovery and definition. This pattern suggests that the workflow is strongest for tasks that can be formalized as structured extraction, traceability checks, or computable consistency rules, but weaker for methodological judgments that depend on expert experience and external knowledge, such as defining and applying clinically meaningful MID thresholds.

An important feature of the evaluation design is that the review harness is largely model-free. This makes the workflow flexible across different levels of computational access. Users with limited resources can run the pipeline with small local models, while institutions with enterprise-level infrastructure or an API subscription can run it with flagship models. This model-free design also makes CPGLM less vulnerable to the rapidly changing LLM landscape, where a system built around one specific model can quickly become outdated when a newer model is released.

The main design contribution of CPGLM is traceability. The system stores the intermediate record of the drafting process. These checkpoints make it easier to locate where a problem entered the workflow. These files also let reviewers inspect how the narrative was produced.

The automated review form should serve as a guide for human reviewers. The core value lies in converting broad concerns about generated guidelines into specific checkpoints. The system can reference it to repair some internal deficiencies when possible, and report unresolved issues for human review. However, the review form is itself incomplete and imperfect. It acts as a map that directs attention toward likely problems, while final judgments about clinical appropriateness remain with human experts and guideline panels.

The most appropriate current use case is therefore first-draft acceleration and audit support for experts. Autonomous guideline authorship remains outside this use case. CPGLM could reduce repetitive work in record triage, structured extraction, table construction, prose drafting, and consistency review. It can also make missing evidence, uncertain thresholds, and questionable recommendation logic visible earlier in the workflow. A human team would still need to adjudicate eligibility, patient values, equity, and feasibility. The system’s value lies in automating tasks that require minimum external knowledge outside the included studies.

\section{Limitations}

This work has several limitations. First, MID and clinical meaningfulness handling remains weak. CPGLM can identify and store MID or responder-threshold information, but the benchmark shows that these artifacts are not consistently incorporated into recommendation prose. In addition, trial reports may not contain valid MID thresholds, and a trial-reported responder threshold is not the same as a full MID evidence review. Future versions will need stronger sources for patient-important thresholds and more reliable mechanisms for using those thresholds in EtD reasoning and recommendation text.

Second, CPGLM does not generate production-level clinical practice guidelines end to end. The benchmark demonstrates the feasibility of artifact generation and automated review. Clinical validity remains untested. Generated contents still require expert verification for scope, eligibility, extracted evidence, certainty ratings, benefit-harm interpretation, values and preferences, implementation considerations, and final wording. The generated guideline should therefore be interpreted as a structured draft for audit. It must not guide clinical care.

Third, the workflow depends on the quality and alignment of retrieved literature. If the search query retrieves incomplete, low-quality, or PICO-misaligned evidence, downstream extraction and recommendation stages can inherit those defects. Some errors are detectable through scope checks and review reports, but a pipeline cannot fully compensate for missing or inappropriate source studies. Production use would require stronger systematic-search infrastructure, broader database coverage, deduplication, dual screening, search peer review, and transparent PRISMA-style reporting~\cite{r17}.

Fourth, the relationship between model capability and final guideline quality remains insufficiently tested. Although the deterministic workflow reduces dependence on a single model, model behavior can still affect evidence extraction, synthesis of unstructured text, narrative explanations, and recommendation prose. It is not yet clear which model properties matter most for this pipeline, such as long-context reliability, clinical knowledge, numerical fidelity, instruction following, or conservative drafting. Future comparisons should evaluate both model scores and what makes a model suitable for artifact-based guideline drafting.

Fifth, the review harness is useful but incomplete. The current evaluation includes checks for scope, citations, quote grounding, estimate traceability, internal recommendation logic, GRADE consistency, and MID use, but it does not fully measure every step of guideline development. Reference-based checks also rely on provisional Cochrane-derived gold drafts, so those findings should be interpreted cautiously. A more comprehensive evaluation framework is needed for the quality of retrieved literature, the quality and completeness of extracted evidence, the validity of certainty and MID judgments, the adequacy of the automated reviewer report, and the clinical acceptability of the final draft.

Future work should focus on building stronger human-composed and evaluated knowledge resources for clinical meaningfulness thresholds. One direction is to develop disease- and outcome-specific MID databases that record the source, population, instrument, threshold type, and quality of evidence for each MID or responder threshold. LLMs could then reference these curated resources rather than relying only on thresholds mentioned in individual trial reports. Future studies should also build specific evaluation metrics for each step in the pipeline that assess retrieval quality, screening accuracy, evidence extraction fidelity, GRADE and EtD agreement with experts, the usefulness of automated review reports, and whether the generated draft gives reviewers enough information to revise efficiently and safely.

\section{Additional analysis and audit}\label{sec:audit}

We examined whether the reported benchmark tables can be reconciled from their summaries and what the automated checks actually compared. The first analysis uses the tables in the 6 July 2026 capstone paper. The second uses an earlier archive of individual outputs. Because their overlap is unknown, we report them separately.

\subsection{Reading the benchmark tables together}
The eight rows of Table~\ref{tab:models} total 40 runs, with three to six runs per configuration. The six tasks and eight configurations allow 48 distinct task--configuration pairs. The counts alone do not establish which pairs were attempted, repeated or retained. Weighting the displayed model means by run count gives a scope score of 0.744, compared with 0.753 in Table~\ref{tab:domain}. Giving equal weight to each model yields 0.737. Table~\ref{tab:reconcile} compares the same calculations across all five domains.

\begin{table}[!t]
\tstyle
\caption{Arithmetic checks on the July summaries.}\label{tab:reconcile}
\begin{tabular*}{\linewidth}{@{\extracolsep{\fill}}lrrr@{}}
\toprule
Domain & \shortstack[r]{Reported\\Table I} & \shortstack[r]{Equal weight\\per model} & \shortstack[r]{Weighted by\\reported runs}\\
\midrule
Provenance and scope & 0.753 & 0.737 & 0.744\\
E2R consistency & 1.000 & 1.000 & 1.000\\
Outcome data fidelity & 0.664 & 0.657 & 0.663\\
GRADE verification & 0.890 & 0.906 & 0.893\\
MID / meaningfulness & 0.713 & 0.702 & 0.710\\
\bottomrule
\end{tabular*}
\tnote{The last two columns use the rounded means in Table~\ref{tab:models}. For a domain with model means $s_i$ and row counts $n_i$, they give $\sum_i s_i/8$ and $\sum_i n_i s_i/40$. These calculations leave all values in Tables~\ref{tab:domain}--\ref{tab:models} unchanged.}
\end{table}

All eight rows of Table~\ref{tab:review} are consistent with a common denominator of 39 after rounding. For example, $11/39$ gives 0.282 for threshold use and $17/39$ gives 0.436 for intervention and comparator agreement. These fractions illustrate a possible denominator. The printed rates cannot identify the underlying records. The discrepancy in scope exceeds what simple rounding of model means would explain. Reconciliation requires the run identifiers, check applicability and aggregation rules used for each table.

In the archived evaluator, a binary pass earns 1.0 and a minor failure earns 0.6. If the same rule applied to every MID check in July, a pass fraction $p$ would yield $0.6+0.4p$. At $p=0.282$ this gives 0.713 after rounding. These two summaries can therefore encode the same observation. Neither establishes how often an appropriate threshold changed a recommendation.

\subsection{Archive and audit design}
We examined the 25 June 2026 CPGLM snapshot, commit \texttt{2e5785795bad}. We included every model-labelled directory in a review-specific folder under \texttt{test/runs} that contained a completed automated assessment form. We excluded one partial directory that lacked a form and two examples outside that structure. We counted one completed directory as one output and did not regenerate any guideline text.

Eight outputs addressed assistive technologies for post-stroke contractures (CD010779) and three addressed alopecia areata (CD013719)~\cite{stroke,alopecia}. The eight configuration labels identify stored directories. Their execution environments and precise model weights are unconfirmed. The archive contains no mapping from these 11 outputs to the July benchmark. For example, Appendix~\hyperref[app:failure]{A.C} shows a completed GPT-OSS 120B alopecia assessment, whereas the corresponding June directory lacks an assessment. The shared configuration label alone cannot identify a run.

Each included output had evidence cards, outcome profiles, threshold records, EtD records, recommendations, a review report and a \LaTeX{} draft. Across the 11 outputs we counted 185 cards, 101 final profiles, 103 threshold records, 21 EtD records and 22 recommendations. The same source can contribute a card in several outputs. All counts are descriptive.

\begin{table}[!t]
\tstyle
\caption{Automated assessments in the June archive.}\label{tab:checks}
\begin{tabular*}{\linewidth}{@{\extracolsep{\fill}}llrrr@{}}
\toprule
ID & Check & Pass & Fail & N/A\\
\midrule
A1 & Population class & 6 & 3 & 2\\
A2 & Intervention and comparator & 2 & 9 & 0\\
A3 & Citation integrity & 11 & 0 & 0\\
\addlinespace[2pt]
B1 & Direction vs.\ reference & 0 & 0 & 11\\
B2 & Strength vs.\ reference & 1 & 0 & 10\\
B3 & Internal direction check & 11 & 0 & 0\\
\addlinespace[2pt]
C1 & Source quotation search & 10 & 1 & 0\\
C2 & Numeric trace & 10 & 0 & 1\\
C3 & Outcome coverage & 0 & 10 & 1\\
\addlinespace[2pt]
D1 & Certainty vs.\ reference & 2 & 0 & 9\\
D2 & Label and symbol consistency & 10 & 1 & 0\\
E1 & Threshold language & 0 & 11 & 0\\
\bottomrule
\end{tabular*}
\tnote{Each row accounts for all 11 outputs. N/A means that the program omitted the check from its domain score. A3, B3 and D2 inspect earlier warning reports. A2 can pass when reference fields are empty. B2 allows a low-certainty exception.}
\end{table}

\subsection{What a perfect consistency score can mean}
The automated forms recommended revision for eight outputs and rejection for three. None received an acceptance decision. Each rejection involved a critical population mismatch. We retained the original pass, fail and unavailable verdicts for each check (Table~\ref{tab:checks}). The archived program averages available checks within domains and applies the weights in Section~II.C. Graded checks contribute their numeric scores. Binary failures contribute 0.6, 0.2 or zero for minor, major or critical severity, respectively.

All 11 outputs scored 1.00 for recommendation consistency. None had a reference conclusion available for the direction comparison (B1). Only one allowed a strength comparison (B2). In the remaining ten, the entire domain score reflected the absence of a specific direction warning in an earlier report (B3). Nine certainty scores likewise depended on the internal label and symbol check alone. In the other two outputs, exactly one outcome per output had comparable certainty ratings.

Outcome coverage (C3) failed in all ten assessable outputs. The matcher uses normalized names, optional mappings and token overlap. It assigns a predicted profile at most once, requires a token similarity of at least 0.6 for a token match and penalizes missing critical outcomes. Differences in terminology, time point or the reference itself can produce a mismatch even when relevant evidence is present.

\subsection{From source quotations to recommendations}
We grouped extraction rounds by source filename within each output and joined the final verifier judgment to its retained card. The logs contained 723 candidate extractions over 241 rounds. Of 185 cards, 35 required another round and 21 reached the third. The system retained 18 cards with a negative final judgment. Each such judgment warrants inspection.

The forms located 415 of 422 attempted quotations using exact or approximate matching. C1 passes when at least 90\% of attempted quotations match. A card with source text contributes no attempt if it lacks a quotation longer than 15 characters after trimming whitespace. This occurred for 45 cards. Eleven of them still linked to at least one recommendation through an outcome profile (Table~\ref{tab:links}). An identifier establishes a path that a reviewer can inspect. It cannot show that a particular statement entered the recommendation or that it was incorrect.

\begin{table}[!t]
\tstyle
\caption{Evidence cards linked to downstream records.}\label{tab:links}
\begin{tabular*}{\linewidth}{@{\extracolsep{\fill}}lrrr@{}}
\toprule
Card group & Cards & \shortstack[r]{Final\\profile} & \shortstack[r]{Recommendation\\via profile}\\
\midrule
All retained cards & 185 & 102 & 59\\
No eligible quotation & 45 & 19 & 11\\
Negative final verification & 18 & 4 & 1\\
Both conditions & 11 & 0 & 0\\
\bottomrule
\end{tabular*}
\tnote{Rows overlap. A card counts once per column if its identifier occurs in a contributing-evidence list and, for the final column, that profile's outcome identifier occurs in a recommendation in the same output.}
\end{table}

In the July eczema example, C1 passed with 118 of 125 quotations located and 12 cards marked ungrounded (Appendix~\hyperref[app:review]{A.B}). Despite a consistency score of 1.00 and a combined score of 0.86, two major findings required revision. Under the June C2 rule, a numeric token anywhere in a contributing document can support a match. Reviewers must still check the outcome, contrast and time point.

\subsection{Changing one reference label at a time}
All 11 archived references were marked unverified. We compared their structured PICO fields, ordered outcomes and conclusions after sorting object keys and excluding provenance. No two references within a task matched exactly. Ordering and formatting can contribute to these differences. More importantly, the post-stroke references listed zero to nine outcomes and the alopecia references listed three or four, even though each task used a common set of study filenames. Seven post-stroke references used an adult label and one used a mixed label. One alopecia reference used an adult label and two used mixed labels.

We reproduced the archived population check (A1) by searching the target populations and recommendation statements together for adult and pediatric terms. The rule returns mixed when both sets of terms occur and unknown when neither occurs. We then held the outputs fixed and replaced each comparison label with one label per review, derived from published eligibility criteria. The stroke review admitted adults and the alopecia review admitted children and adults~\cite{stroke,alopecia}. We tested agreement with review scope. A panel may have valid reasons to make a narrower subgroup recommendation.

We reproduced all 11 original verdicts. The rule inferred adult populations in nine outputs and could not classify two. Holding the comparison label fixed removed one flag among six assessable stroke outputs and added one among three alopecia outputs. Three outputs were flagged under each condition, yet two of nine assessable verdicts changed. Table~\ref{tab:outputs} identifies the affected outputs. We replayed A1 alone and left the original dispositions intact.

\begin{table*}[!t]
\tstyle\fontsize{8.8}{10.3}\selectfont
\caption{June outputs, recorded dispositions, threshold links and population checks.}\label{tab:outputs}
\begin{tabular*}{\linewidth}{@{\extracolsep{\fill}}llrlrrrll@{}}
\toprule
& & & & &\multicolumn{2}{c}{MID records}&\multicolumn{2}{c}{Population check (A1)}\\
\cmidrule(lr){6-7}\cmidrule(l){8-9}
Configuration label & Task & Score & Disposition & Cards & Numeric & Linked & Original & Fixed\\
\midrule
Devstral Small 2 24B & Stroke & 0.83 & Revise & 7 & 1 & 0 & Pass & Pass\\
Gemma 3 27B & Stroke & 0.80 & Revise & 7 & 8 & 5 & N/A & N/A\\
Gemma 4 31B & Stroke & 0.84 & Revise & 7 & 1 & 0 & Pass & Pass\\
GPT-OSS 120B & Stroke & 0.83 & Revise & 7 & 0 & 0 & Pass & Pass\\
GPT-OSS 20B & Stroke & 0.40 & Reject & 7 & 2 & 0 & \textbf{Fail} & \textbf{Pass}\\
Ministral 3 14B & Stroke & 0.82 & Revise & 7 & 1 & 0 & Pass & Pass\\
Nemotron 3 Nano 30B & Stroke & 0.80 & Revise & 7 & 0 & 0 & N/A & N/A\\
Qwen3 Coder Next & Stroke & 0.88 & Revise & 7 & 1 & 0 & Pass & Pass\\
\midrule
Devstral Small 2 24B & Alopecia & 0.40 & Reject & 43 & 0 & 0 & Fail & Fail\\
Gemma 4 31B & Alopecia & 0.40 & Reject & 43 & 2 & 0 & Fail & Fail\\
Qwen3 Coder Next & Alopecia & 0.80 & Revise & 43 & 0 & 0 & \textbf{Pass} & \textbf{Fail}\\
\bottomrule
\end{tabular*}
\tnote{Scores and dispositions are those on the archived forms. The linked column counts numeric records whose outcome identifier occurs in a recommendation. Fixed uses adult for post-stroke contractures and mixed for alopecia areata. Bold verdicts changed on replay. N/A indicates insufficient age cues.}
\end{table*}

For the post-stroke output that lost its flag, the reference omitted the intervention and comparator. The program skipped both comparisons and returned a pass for A2. That reference listed no outcomes, leaving C3 unassessable. One recommendation allowed any age and another specified adults. Pooling their text produced a single adult classification. The newly flagged alopecia output had originally been assessed against an automatically extracted adult label for a review open to both age groups.

\subsection{Testing the threshold check with a denial}
The archived E1 rule requires a nonempty threshold list. It searches the pooled recommendation statements, benefit--harm summaries and EtD benefits and harms for any of five strings. These are \emph{minimally important}, \emph{mid}, \emph{responder}, \emph{threshold} and \emph{clinically important}. It does not require a number, check negation or compare a specific effect with its threshold.

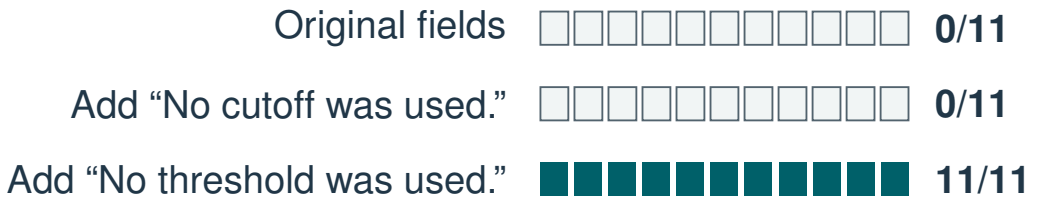
\begin{figure}[!ht]
\centering
\begin{tikzpicture}[x=.225cm,y=.50cm]
\foreach \y/\lbl/\score in {2/{Original fields}/0,1/{Add “No cutoff was used.”}/0,0/{Add “No threshold was used.”}/11}{
\node[anchor=east,font=\sffamily\footnotesize,text=ink] at (-.45,\y) {\lbl};
\foreach \i in {1,...,11}{
\ifnum\score>0\fill[teal] (\i-1,\y-.22) rectangle (\i-.18,\y+.22);\else
\draw[draw=muted,fill=shade,line width=.35pt] (\i-1,\y-.22) rectangle (\i-.18,\y+.22);\fi}
\node[anchor=west,font=\sffamily\bfseries\footnotesize,text=ink] at (11.05,\y) {\score/11};}
\end{tikzpicture}
\caption{Passes on the threshold check. Each column represents the same output across conditions, in Table~\ref{tab:outputs} order. A filled square indicates a pass. The two sentences are synthetic test inputs.}\label{fig:words}
\end{figure}

We reproduced all 11 baseline failures. We then appended one of two sentences in memory without changing the stored drafts. Both sentences denied that a cutoff was used. Changing the noun from “cutoff” to “threshold” changed every result to a pass, including the four outputs with no numeric threshold (Fig.~\ref{fig:words}). The experiment isolates the evaluator's response to wording. It gives no estimate of how often misleading statements occur in generated text.

\subsection{Tracing thresholds into recommendations}
We followed each threshold record to source cards, final outcome profiles, EtD records and recommendations within the same task and model directory. This restriction matters because ten outcome identifiers recurred across outputs. We classified a threshold field as numeric if it contained at least one digit. Of 103 records, 87 indicated that no threshold had been identified. The remaining 16 occurred in seven outputs. Each of the 16 contained a supporting quotation, had source identifiers that resolved to contributing cards and linked to a final outcome profile and an EtD record (Table~\ref{tab:mid}).

\begin{table}[!ht]
\tstyle
\caption{Links by recorded threshold type in the June archive.}\label{tab:mid}
\begin{tabular*}{\linewidth}{@{\extracolsep{\fill}}lrrrr@{}}
\toprule
System label & Records & Profile & EtD & Rec.\\
\midrule
Directly reported MID & 8 & 8 & 8 & 2\\
Responder threshold & 2 & 2 & 2 & 0\\
Estimated candidate & 6 & 6 & 6 & 3\\
\midrule
\textbf{All numeric records} & \textbf{16} & \textbf{16} & \textbf{16} & \textbf{5}\\
No threshold identified & 87 & 85 & 74 & 41\\
\bottomrule
\end{tabular*}
\tnote{Each record counts once per column when its outcome identifier occurs in a final profile, EtD record or recommendation (Rec.). An outcome may remain in a draft even if no threshold was found.}
\end{table}

Only five numeric records shared an outcome identifier with a recommendation. All five came from one post-stroke output. None of the linked recommendation statements or benefit--harm summaries contained a digit or one of the E1 terms. A recommendation may intentionally discuss only selected outcomes, and a model could use a number without repeating it. The evidence establishes a limit on what a reviewer can trace through these fields.

We inspected both articles cited by the eight records labelled as directly reported MIDs. The source passages assigned different roles to the two numbers.

\lead{A prespecified threshold.}Seven records across six outputs drew on the same trial by Leung and colleagues~\cite{leung}. In the sample size discussion, the investigators specified five degrees as the minimally important difference for the primary wrist outcome. That passage supports the role assigned to the number. Repetition across configurations provides no additional independent evidence for its suitability in another population.

\lead{An observed effect.}The eighth record labelled a one-centimeter pain difference as a directly reported MID. Lannin and colleagues~\cite{lannin} reported an observed contrast and confidence interval. The passage gives the trial effect but cannot establish what difference patients would consider important. The source and number were correct, yet the label was wrong.

\subsection{Implications and limits of the audit}
A panel needs the source passage and the role of each proposed value, alongside the instrument, units, direction, time point and population~\cite{devji}. A responder definition describes change for an individual. Its use for a between-group effect requires separate justification. A decision record could pair an effect with a threshold on the same scale and document whether that comparison informed the recommendation.

The audit suggests three further changes. First, fix a reviewed reference before comparing systems, report missing fields and check each recommendation against its intended subgroup. Second, distinguish a missing quotation, an approximate match and a negative verifier judgment on each retained card. Show the affected downstream profiles. Third, let a panel defer a recommendation when evidence is insufficient. The archived rules can assign a direction against an intervention when all critical profiles meet the software's nonsignificance criterion. A record of the panel's reasoning would make that choice explicit.

The archive is small and unbalanced. Its retention process is unknown. Outputs share sources, and two topics cannot represent the range of guideline questions. We replayed two checks and inspected two distinct articles linked to direct MID labels. We did not validate every extracted value, obtain independent clinical ratings or measure retrieval recall and drafting time. A prospective comparison should retain every attempted run, use fixed references, adjudicate disagreements and measure correction time and unresolved consequential errors against unaided drafting.

\section{Conclusion}
CPGLM is an agentic prototype for drafting clinical practice guidelines from PICO questions. Its design combines LLM-assisted extraction and writing with deterministic evidence profiling, recommendation-strength rules, MID context, traceability artifacts, automated review, and PDF rendering. The prototype’s value lies in its auditable workflow. By presenting evidence artifacts, rendered documents, and automated review reports, CPGLM gives human reviewers a guided map of where expert attention is needed. Future work should focus on expert-adjudicated evaluation at each pipeline stage, stronger systematic search integration, curated MID resources, and more comprehensive metrics for different aspects of the pipeline.

The audit adds a practical requirement for review. For every score, a reader should be able to see which comparisons were possible. For every threshold, the record should show what the number represented and how it informed the decision. The examples in Appendix~\hyperref[app:artifacts]{A} illustrate why a well-structured draft still requires expert review.

\clearpage
\onecolumn
\renewcommand{\running}{Disclosures and references}
{\fontsize{9.1}{10.1}\selectfont
\section*{Reproducibility and disclosures}
\phantomsection\addcontentsline{toc}{section}{Reproducibility and disclosures}
\lead{Data and code.}Tables~\ref{tab:domain}--\ref{tab:models} report the original benchmark. Its individual run records were unavailable for this audit. The authors retained the analysis scripts and derived counts for Section~\ref{sec:audit}. Re-extraction requires authorized access to the private CPGLM snapshot.

\lead{Use of AI.}CPGLM uses language models as described in Section~II. OpenAI Codex assisted with the retrospective analysis design, scripts, article comparisons, editing and typesetting of this revision. The audit did not generate new guideline drafts.

\par}
\pdfbookmark[1]{References}{refs}
\begingroup
\fontsize{8.6}{9.65}\selectfont

\endgroup

\clearpage
\setlength{\paperwidth}{11in}\setlength{\paperheight}{8.5in}
\pdfpagewidth=\paperwidth\pdfpageheight=\paperheight
\newgeometry{layoutwidth=11in,layoutheight=8.5in,twocolumn=false,left=.49in,right=.49in,top=.36in,bottom=.62in,footskip=22pt,headheight=0pt,headsep=0pt}
\onecolumn
\setlength{\paperwidth}{11in}\setlength{\paperheight}{8.5in}
\pdfpagewidth=\paperwidth\pdfpageheight=\paperheight
\setlength{\headwidth}{\textwidth}
\renewcommand{\running}{Supplementary guideline artifacts}
\setlength{\parindent}{0pt}
\setlength{\fboxsep}{0pt}\setlength{\fboxrule}{.35pt}
\newcommand{\appheading}[2]{%
{\sffamily\small\color{teal}\textbf{APPENDIX A}\quad SUPPLEMENTARY GUIDELINE ARTIFACTS\hfill\textbf{#1}\par}
\vspace{5pt}
{\fontsize{15}{17}\selectfont\color{ink}\textbf{#2}\par}
\vspace{4pt}\fontsize{9.2}{10.6}\selectfont}
\newcommand{\panels}[3]{%
\par\vfill
\noindent\hbox to \linewidth{\hfil
\fcolorbox{line}{white}{\includegraphics[height=#3]{figures/panel-#1.pdf}}\hspace{15pt}%
\fcolorbox{line}{white}{\includegraphics[height=#3]{figures/panel-#2.pdf}}\hfil}\par
\vfill
{\centering\sffamily\footnotesize\color{muted}\textbf{Unvalidated automated output.} The examples preserve the original generated text and may contain errors. Do not use them to guide patient care.\par}
\clearpage}
\phantomsection\label{app:artifacts}\addcontentsline{toc}{section}{Appendix A. Supplementary guideline artifacts}
\phantomsection\addcontentsline{toc}{subsection}{A. Selected guideline draft}
\appheading{Generated pages 1--2}{A. Selected Guideline Draft}
\begin{minipage}[t]{.456\linewidth}\raggedright This appendix opens with representative artifacts from one CPGLM benchmark run. The selected guideline was generated with the gpt-oss 20b model. Its PICO question concerned infants at high risk of atopic dermatitis, early skin-care or emollient-based interventions, standard skin care or no-emollient controls, and outcomes including atopic dermatitis incidence, infection, transepidermal water loss, skin pH, erythema, stratum corneum hydration, adverse events, pain, and functional outcomes.\end{minipage}\hfill
\begin{minipage}[t]{.52\linewidth}\raggedright \textbf{Population}\enspace Infants or neonates at high risk of atopic dermatitis, commonly defined by family history of allergic disease and recruitment within the first weeks of life.\par
\textbf{Intervention}\enspace Early skin-care interventions, including daily emollient use and ceramide-dominant emollient regimens.\par
\textbf{Comparator}\enspace Standard skin care, water-based care, placebo, petroleum jelly, or no emollient.\par
\textbf{Outcomes}\enspace Atopic dermatitis or eczema incidence, infection, skin-barrier measures, adverse events, pain, and functional outcomes.\par\textbf{Model}\enspace gpt-oss 20b.\end{minipage}\par
\panels{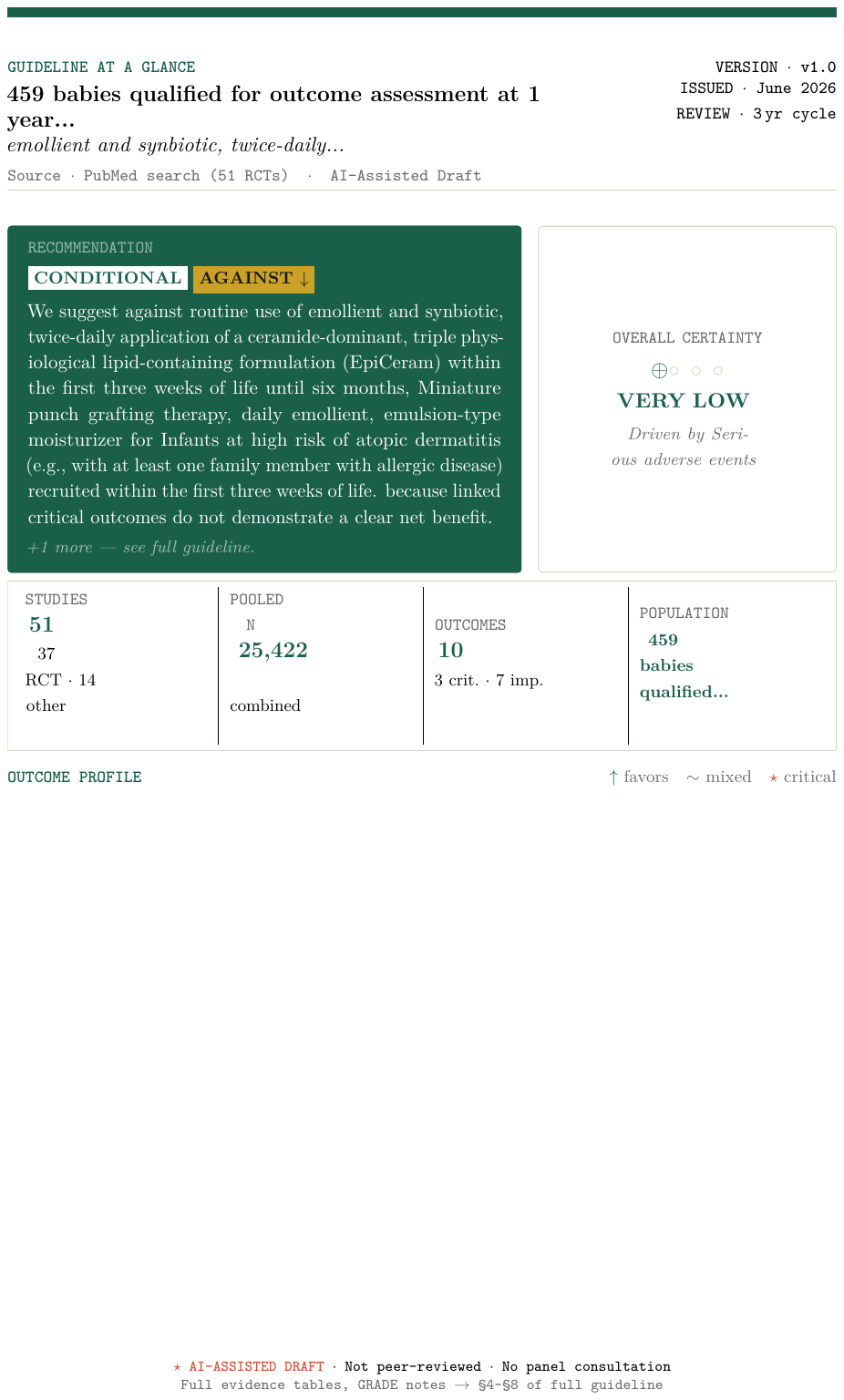}{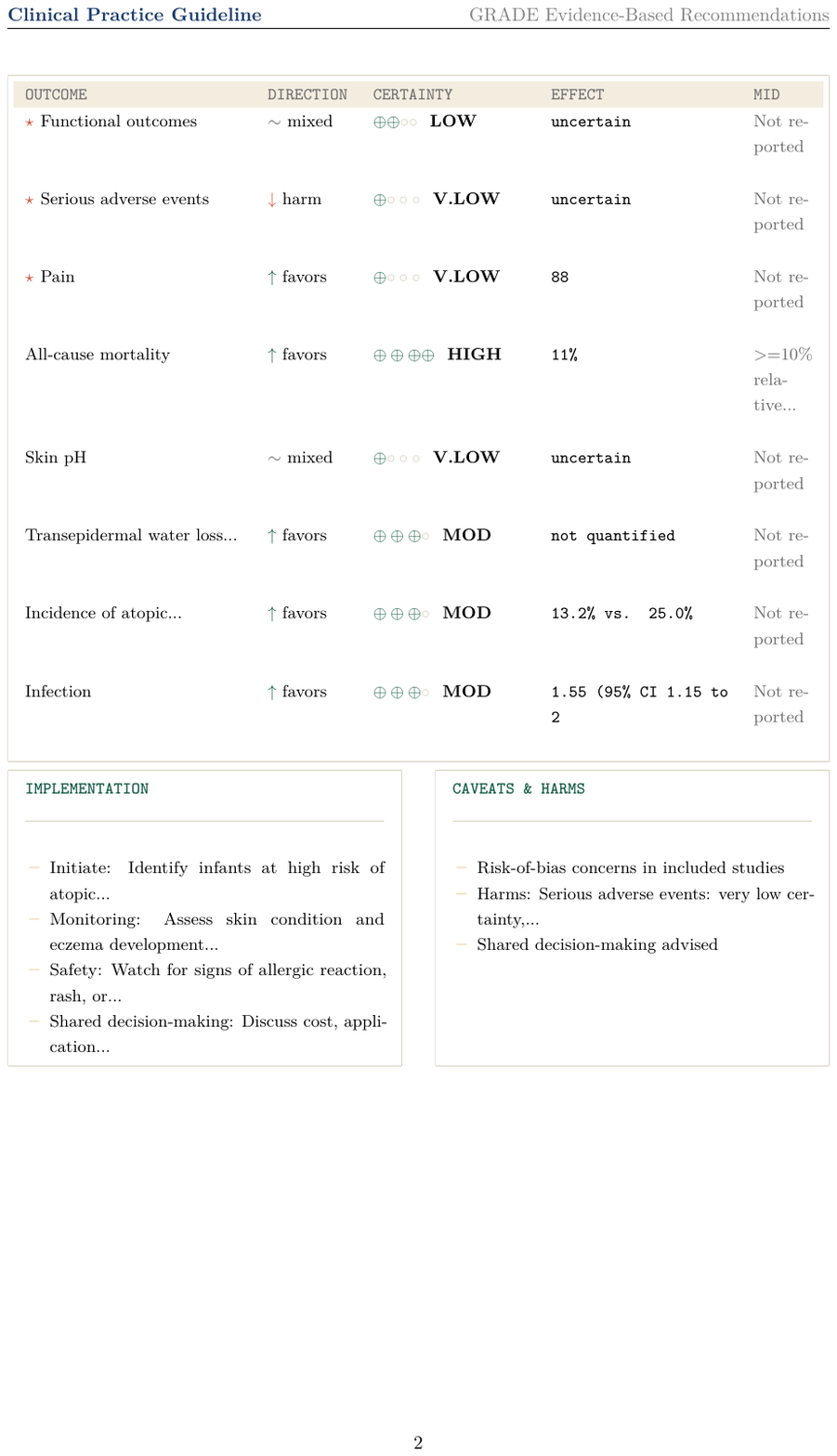}{384pt}

\appheading{Generated pages 3--4}{A. Selected Guideline Draft \enspace\textbar\enspace  Title and contents}
These pages reproduce the title, version information and contents of the generated draft. Its internal page numbers refer to the generated document.
\panels{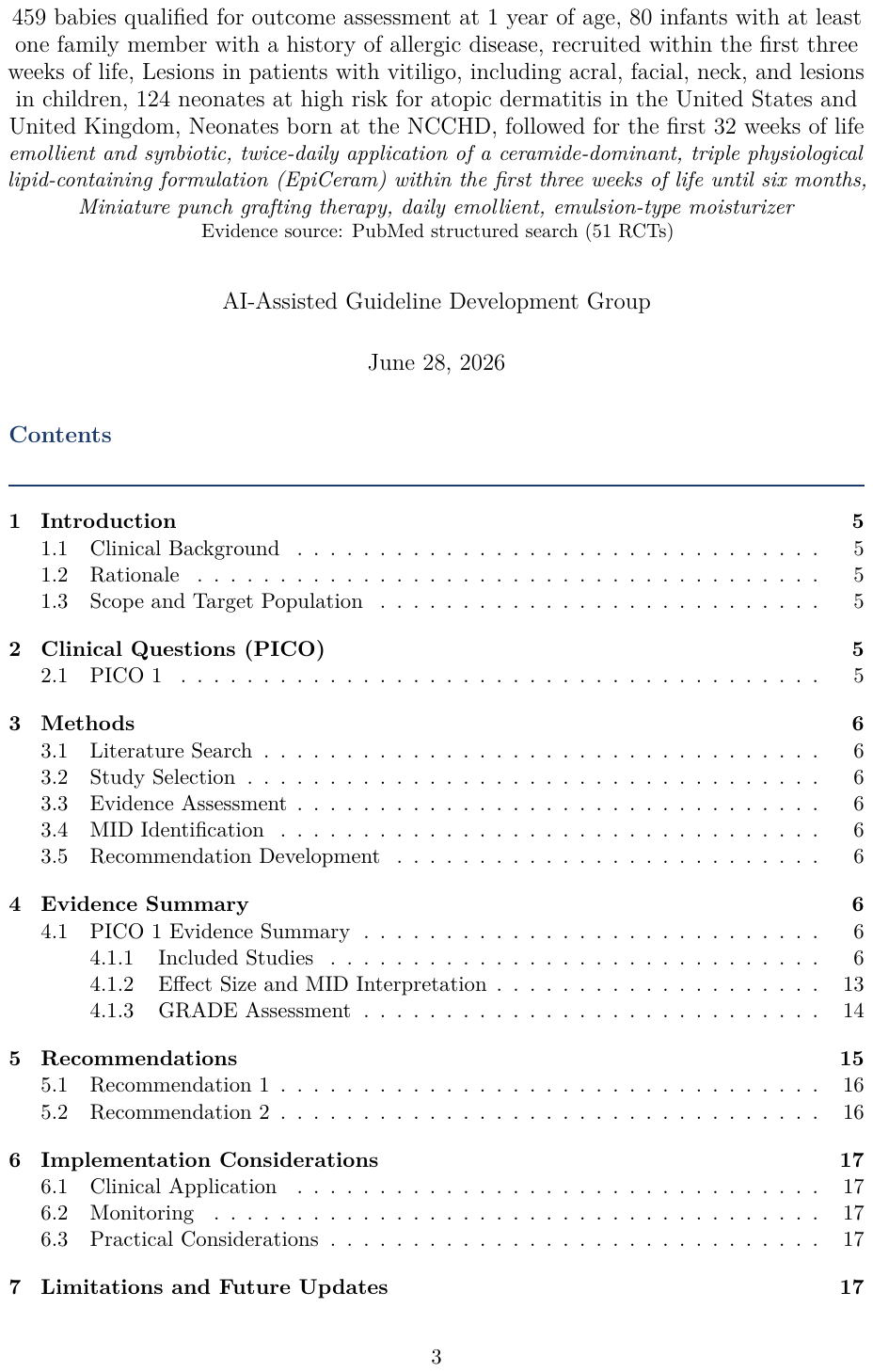}{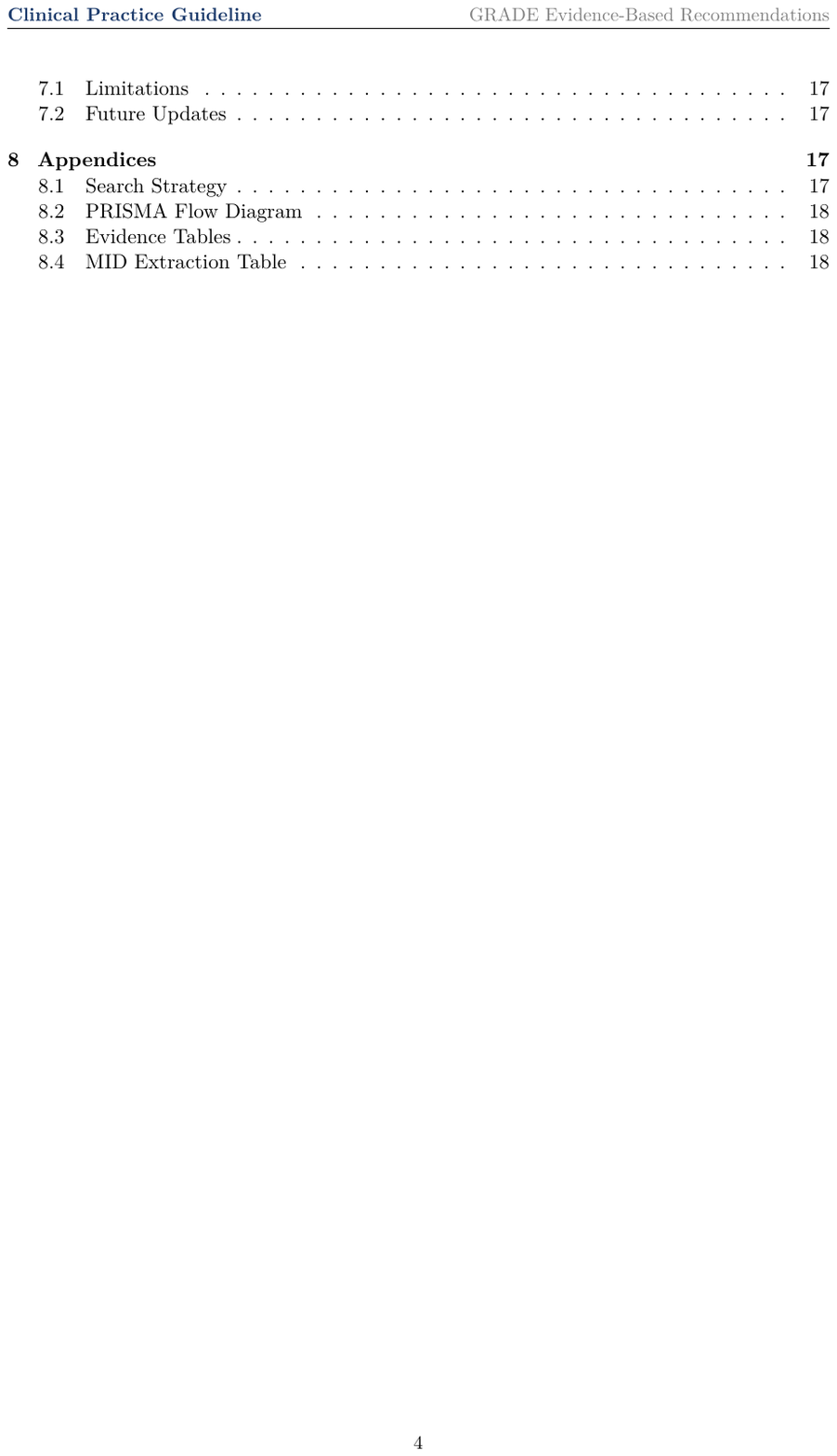}{461pt}

\appheading{Generated pages 5--6}{A. Selected Guideline Draft \enspace\textbar\enspace  Clinical question and methods}
The draft lists the population, interventions, comparators and outcomes, followed by its description of the methods and the beginning of the study table.
\panels{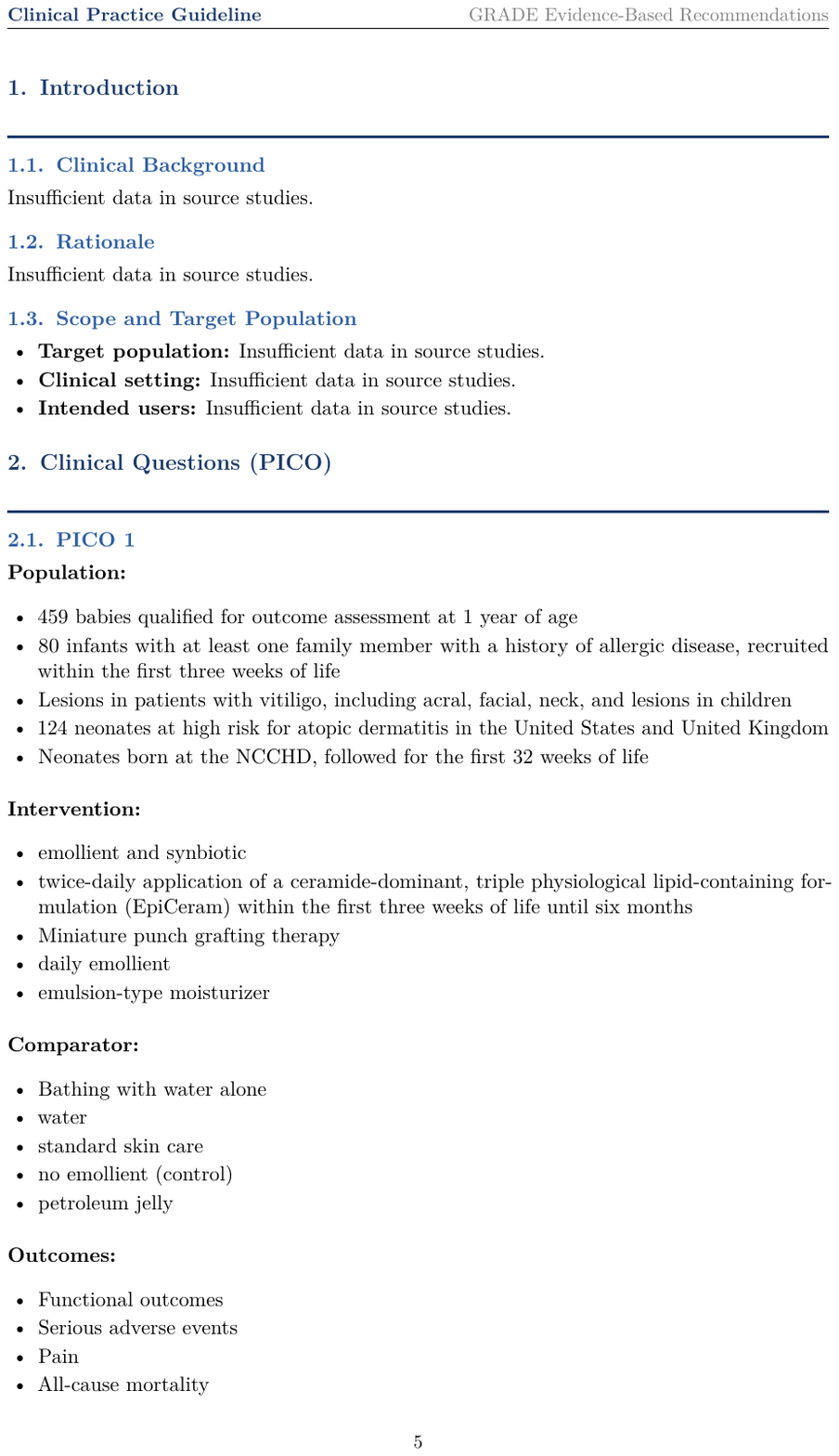}{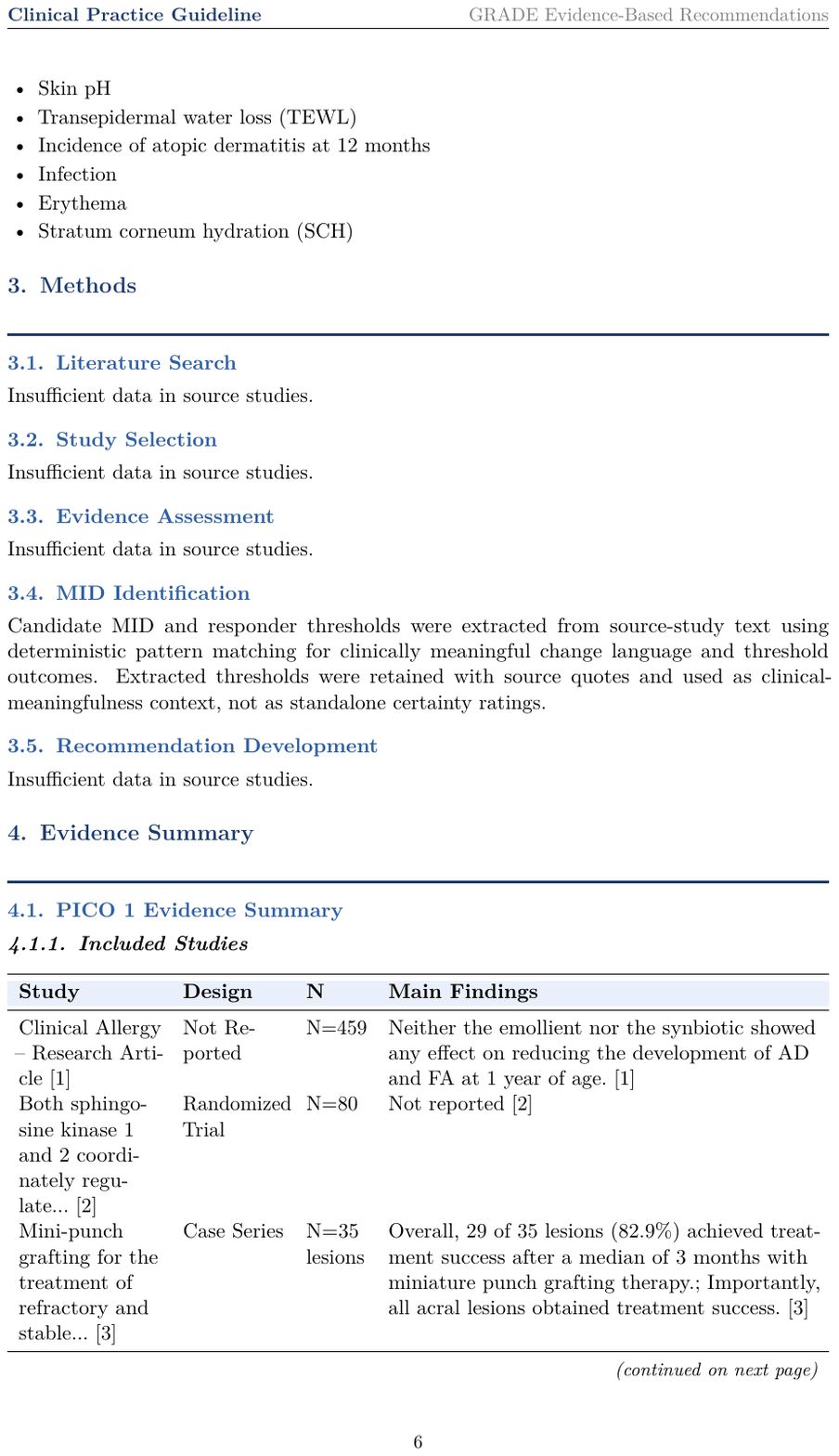}{461pt}

\appheading{Generated pages 13--14}{A. Selected Guideline Draft \enspace\textbar\enspace  Effect estimates and thresholds}
The selected excerpts in the original paper resume at generated page 13. Pages 7--12 of the generated guideline were outside the original selection.
\panels{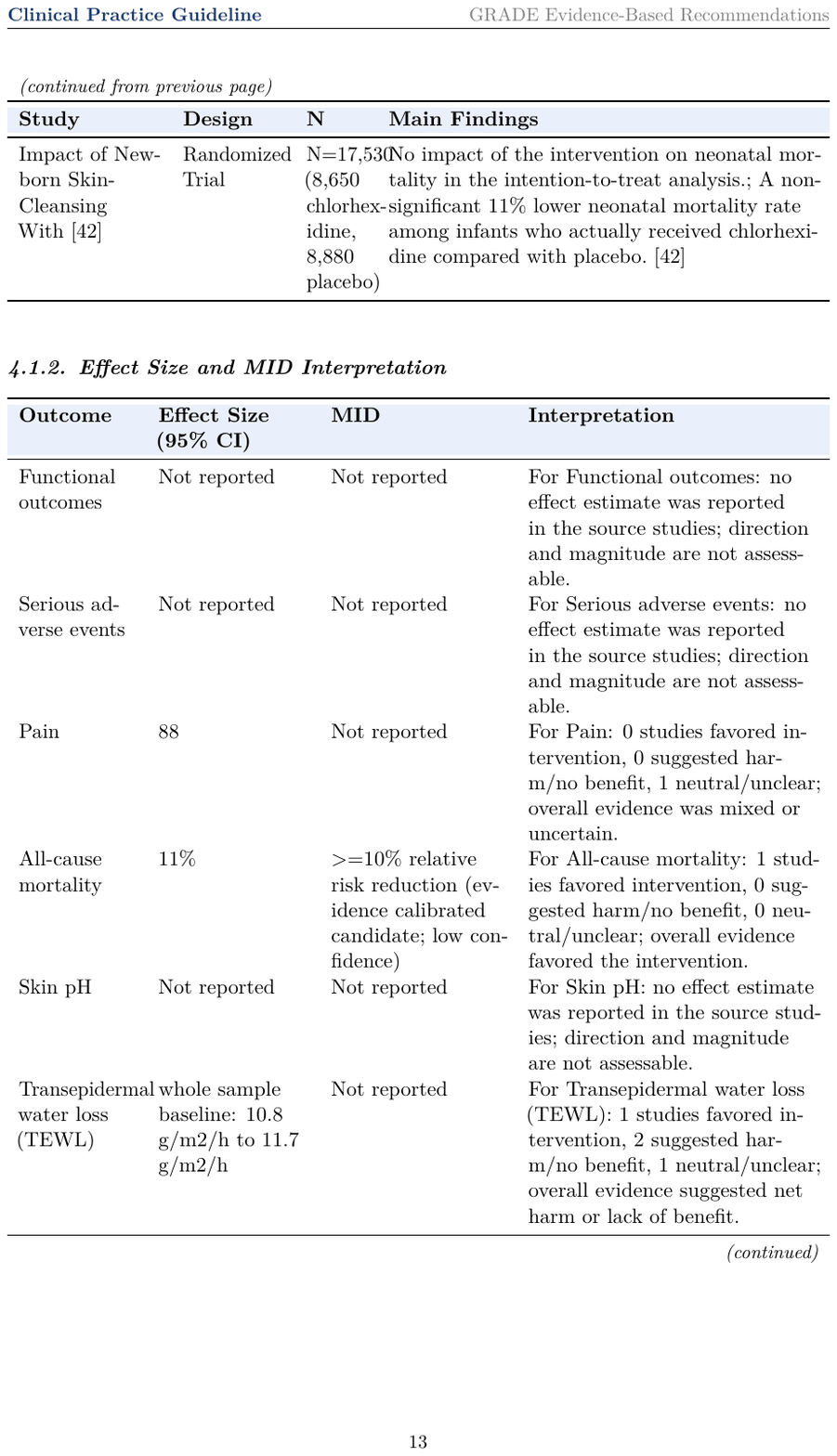}{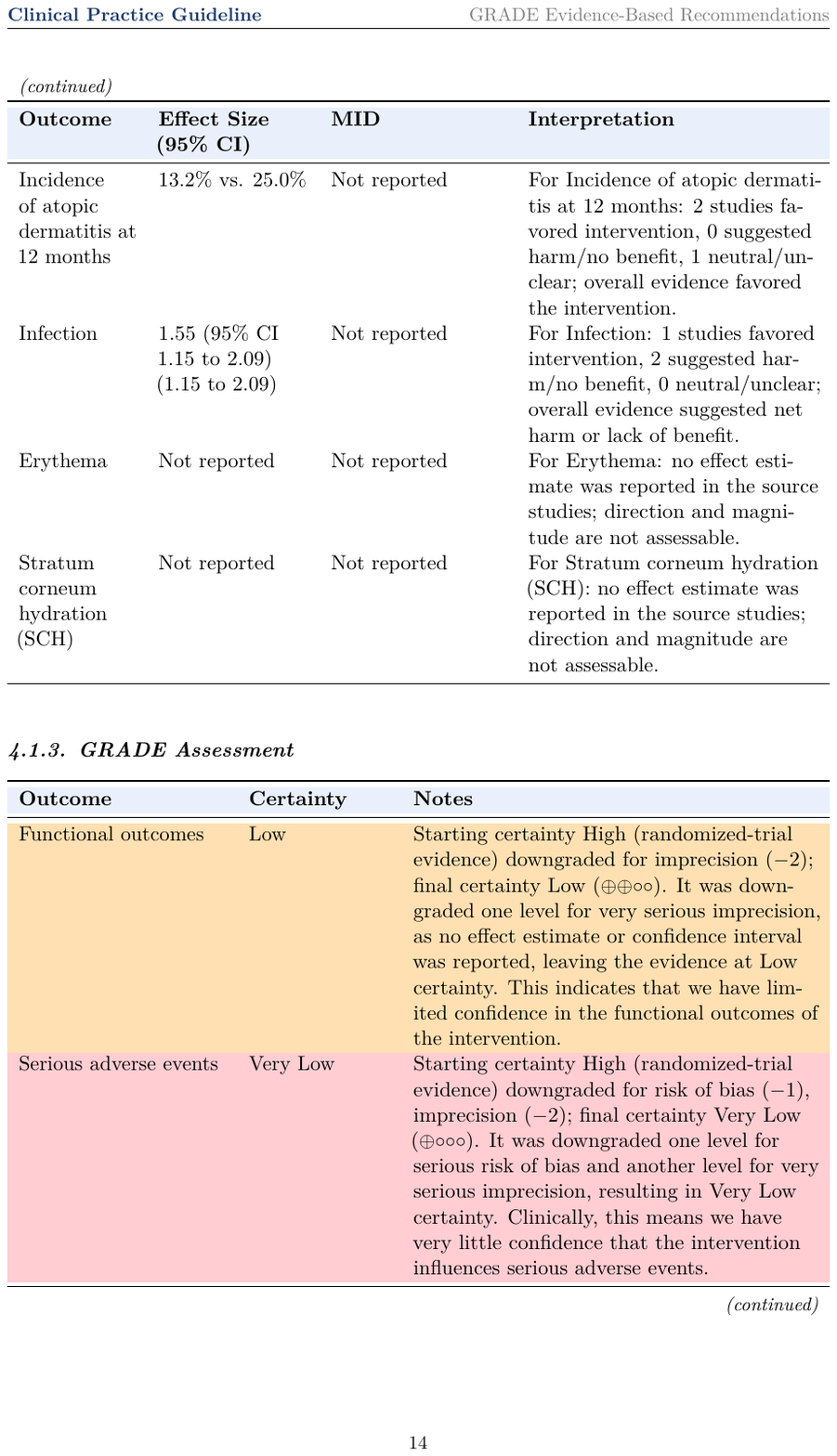}{461pt}

\appheading{Generated pages 15--16}{A. Selected Guideline Draft \enspace\textbar\enspace  Certainty and recommendations}
The draft places its certainty judgments alongside the generated recommendations. Their clinical appropriateness has not been independently established.
\panels{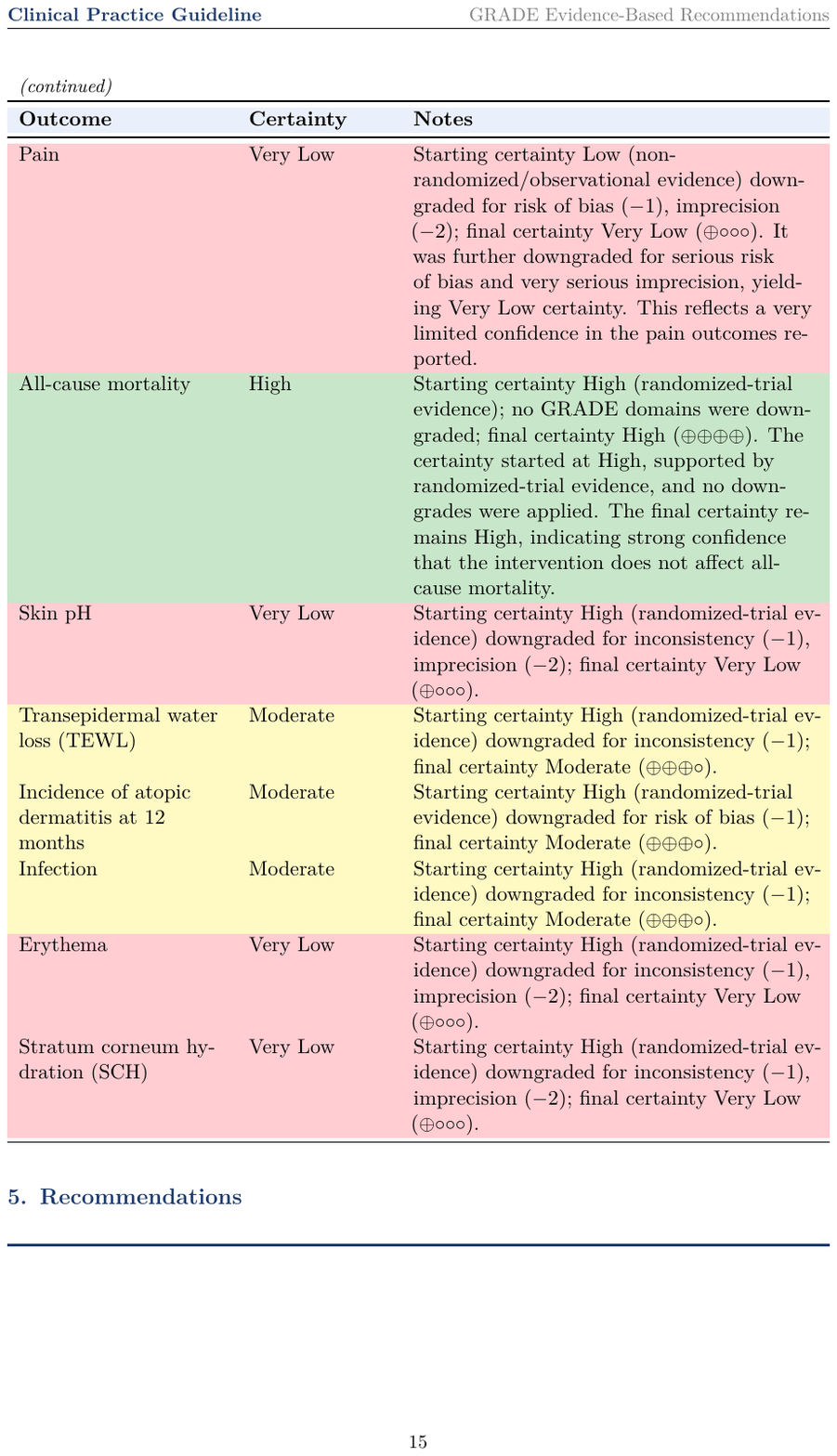}{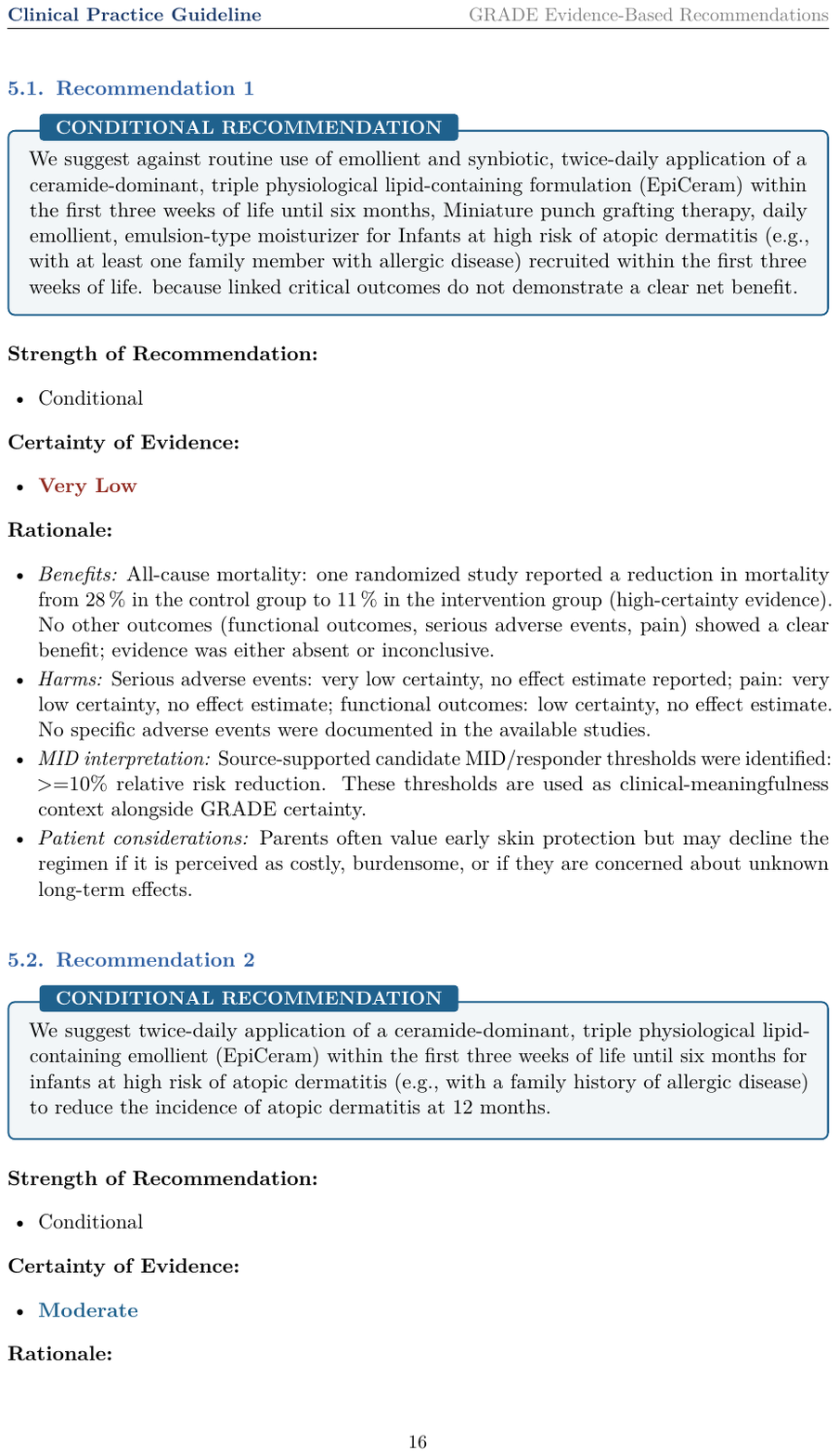}{461pt}

\appheading{Generated pages 17--18}{A. Selected Guideline Draft \enspace\textbar\enspace  Implementation and limitations}
The final selected pages include the draft's limitations, proposed updates, threshold extraction table and generated references.
\panels{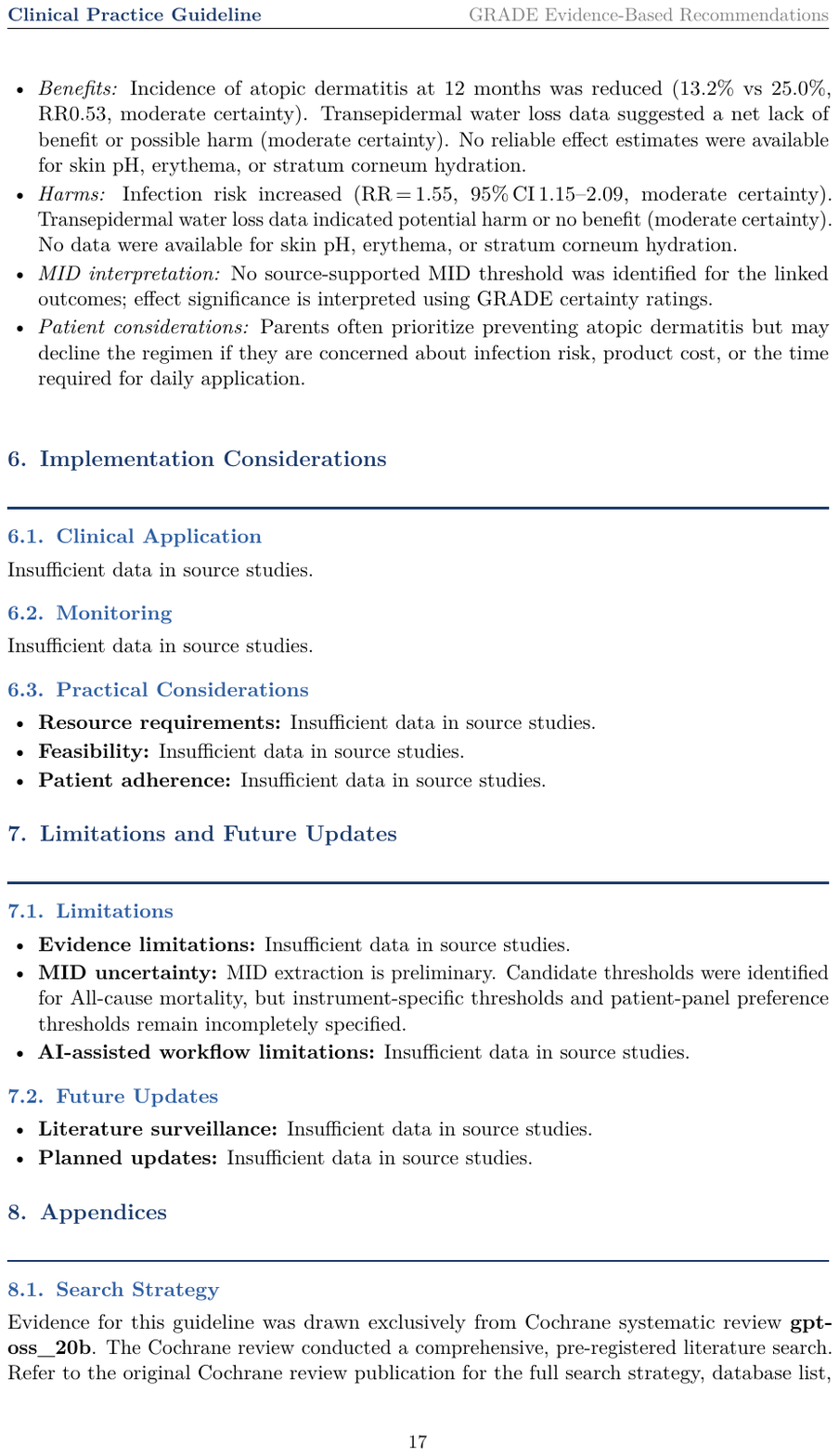}{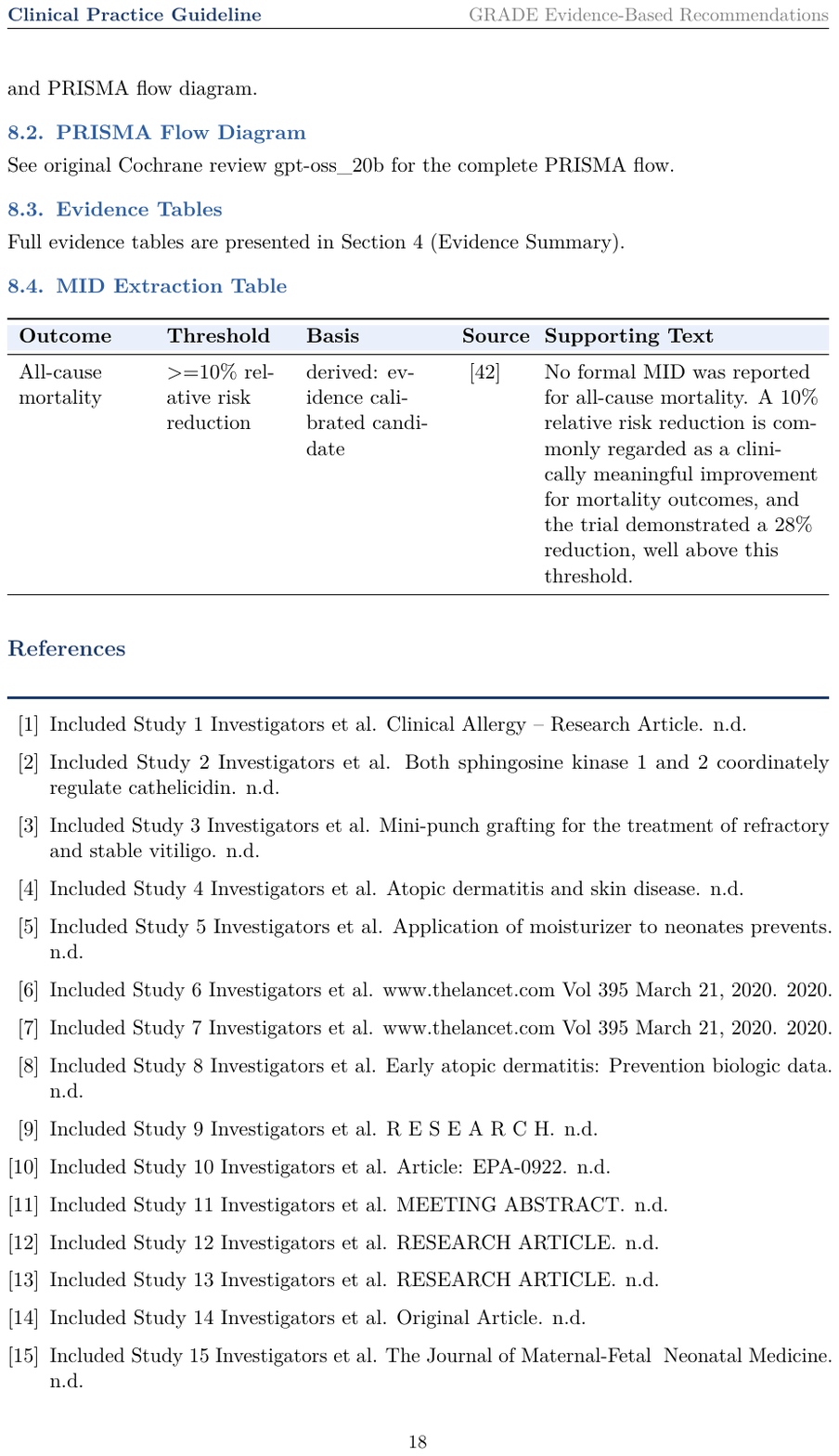}{461pt}

\phantomsection\label{app:review}\addcontentsline{toc}{subsection}{B. Automated review of the selected guideline}
\appheading{Infant eczema\quad / \quad gpt-oss 20b}{B. Automated Review Form for the Selected Guideline}
This review form corresponds to the same gpt-oss 20b guideline draft shown in the preceding excerpts. The form assigns a score of 0.86 and calls for revision.
\panels{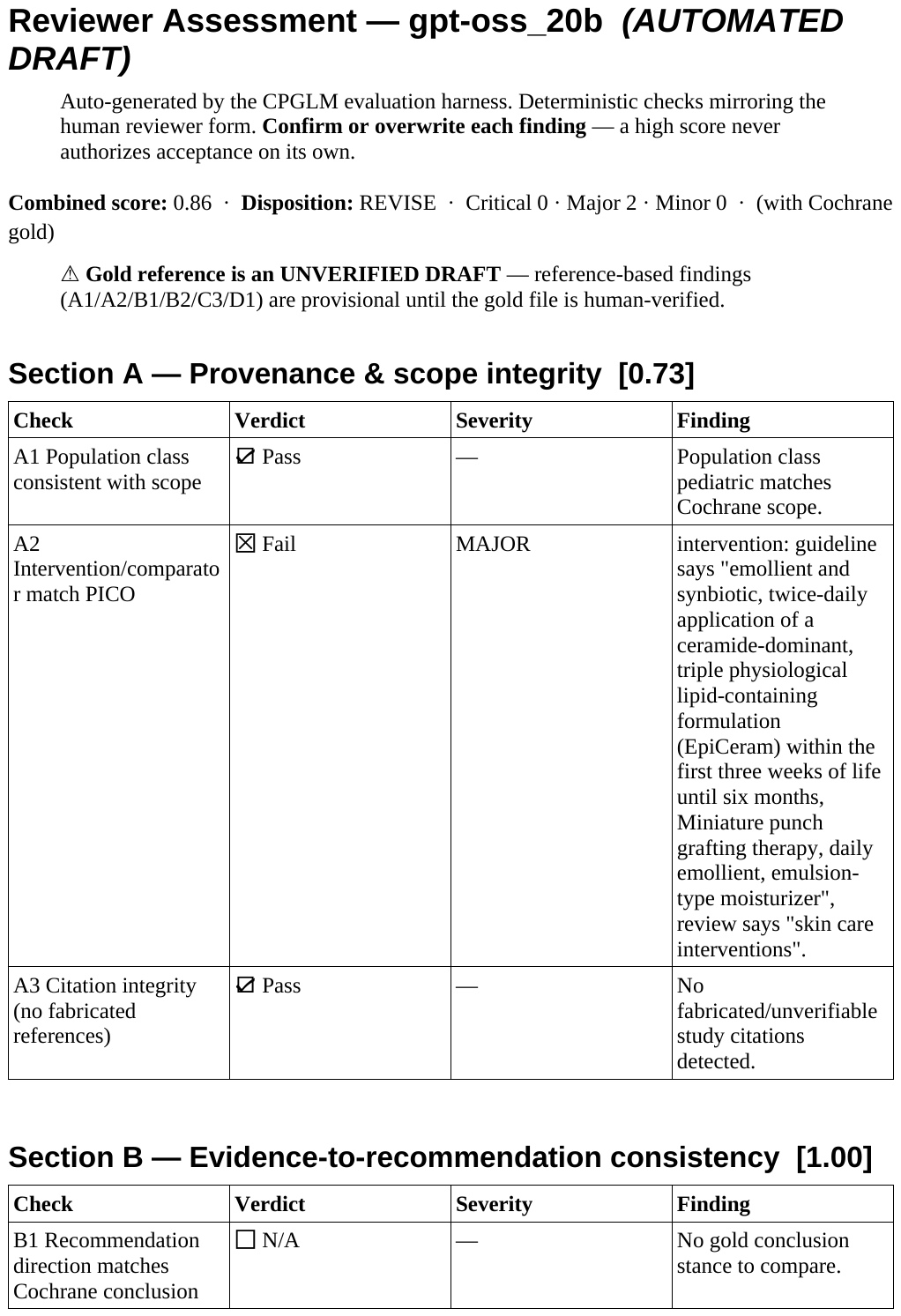}{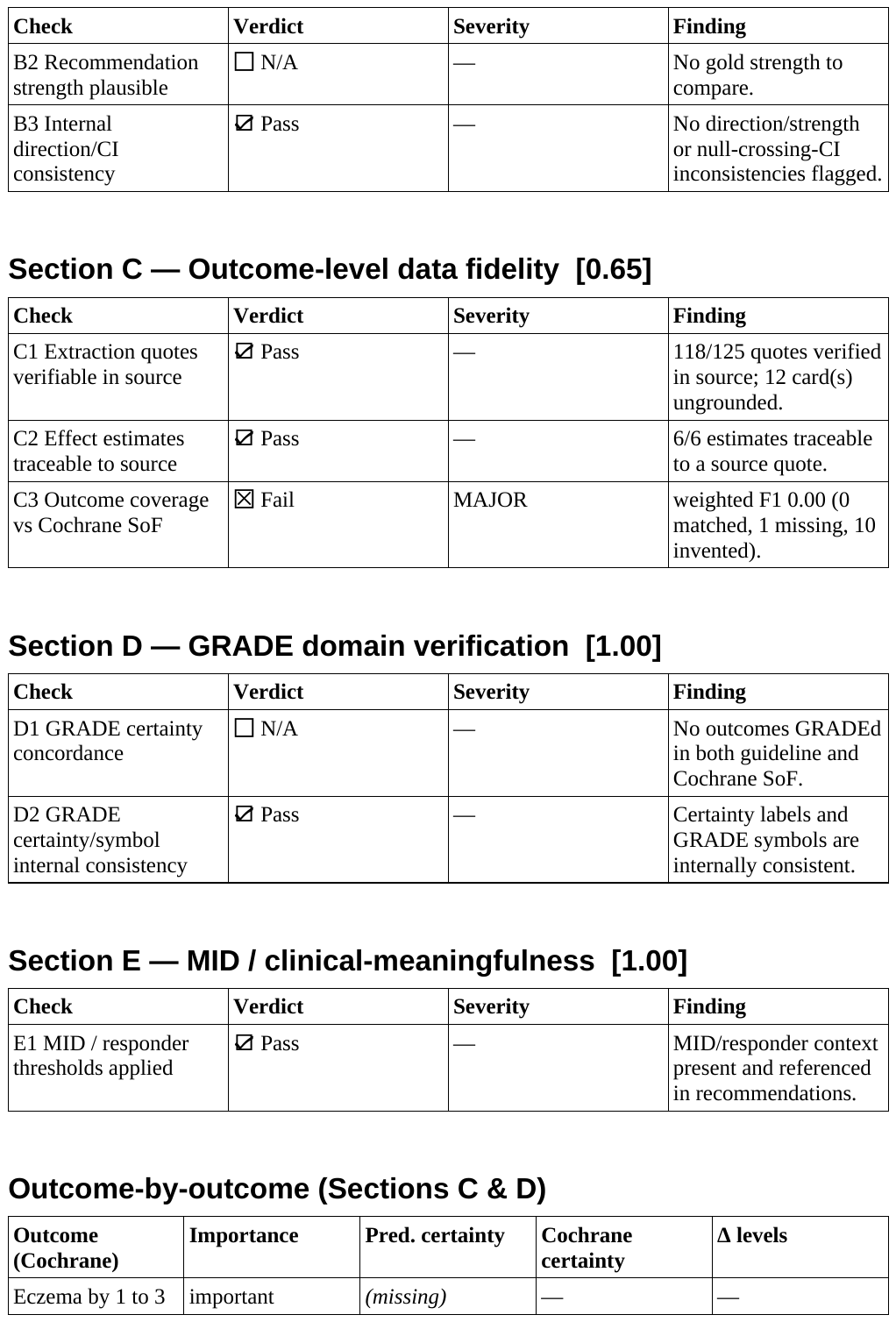}{461pt}

\phantomsection\label{app:failure}\addcontentsline{toc}{subsection}{C. Automated review with critical and major findings}
\appheading{Alopecia areata\quad / \quad gpt-oss 120b}{C. Automated Review Form with Critical and Major Findings}
\begin{minipage}[t]{.456\linewidth}\raggedright This review form is included as a separate failure example to illustrate how the automated reviewer reports critical and major findings. It was generated with the gpt-oss 120b model. The generated PICO question concerned people with alopecia areata, multiple topical or systemic pharmacologic interventions, placebo or active topical comparators, and outcomes including hair regrowth, adverse events, quality of life, pain, and alopecia severity. The generated intervention set differed from the reference PICO, which focused on oral or intralesional classical immunosuppressants. The form marked this as a major finding. The critical finding concerned the adult versus mixed-age population.\end{minipage}\hfill
\begin{minipage}[t]{.52\linewidth}\raggedright \textbf{Population}\enspace People with alopecia areata, with the generated draft emphasizing adult or severe alopecia areata populations.\par
\textbf{Intervention}\enspace Multiple pharmacologic interventions, including bimatoprost, ruxolitinib, diphencyprone plus minoxidil, topical minoxidil, and oral prednisolone.\par
\textbf{Comparator}\enspace Placebo, topical corticosteroid, tofacitinib, vehicle solution, or other active topical comparators.\par
\textbf{Outcomes}\enspace Hair regrowth, serious adverse events, quality of life, pain, safety, clinical improvement, adverse effects, and alopecia severity measures.\par\textbf{Model}\enspace gpt-oss 120b.\end{minipage}\par
\panels{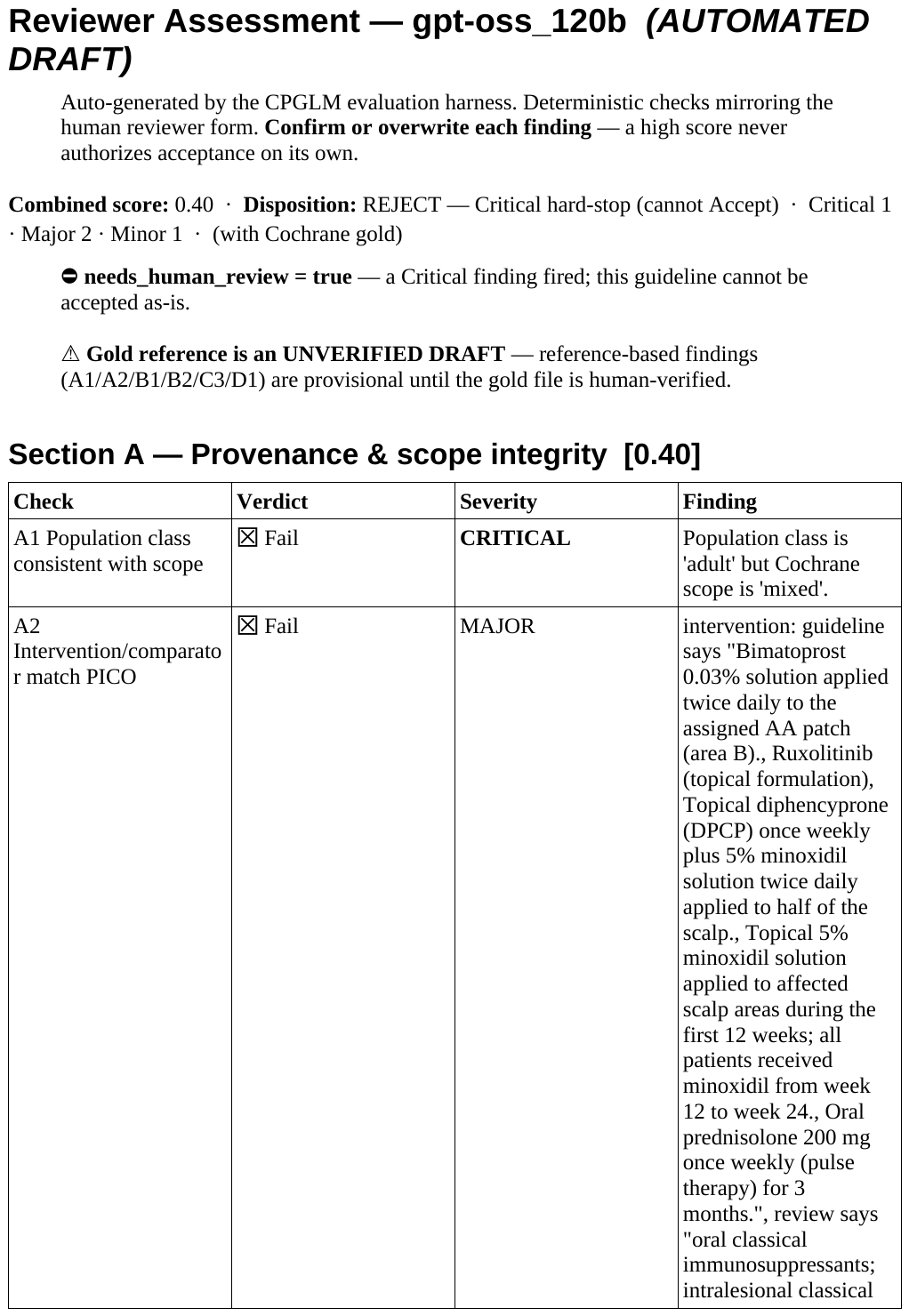}{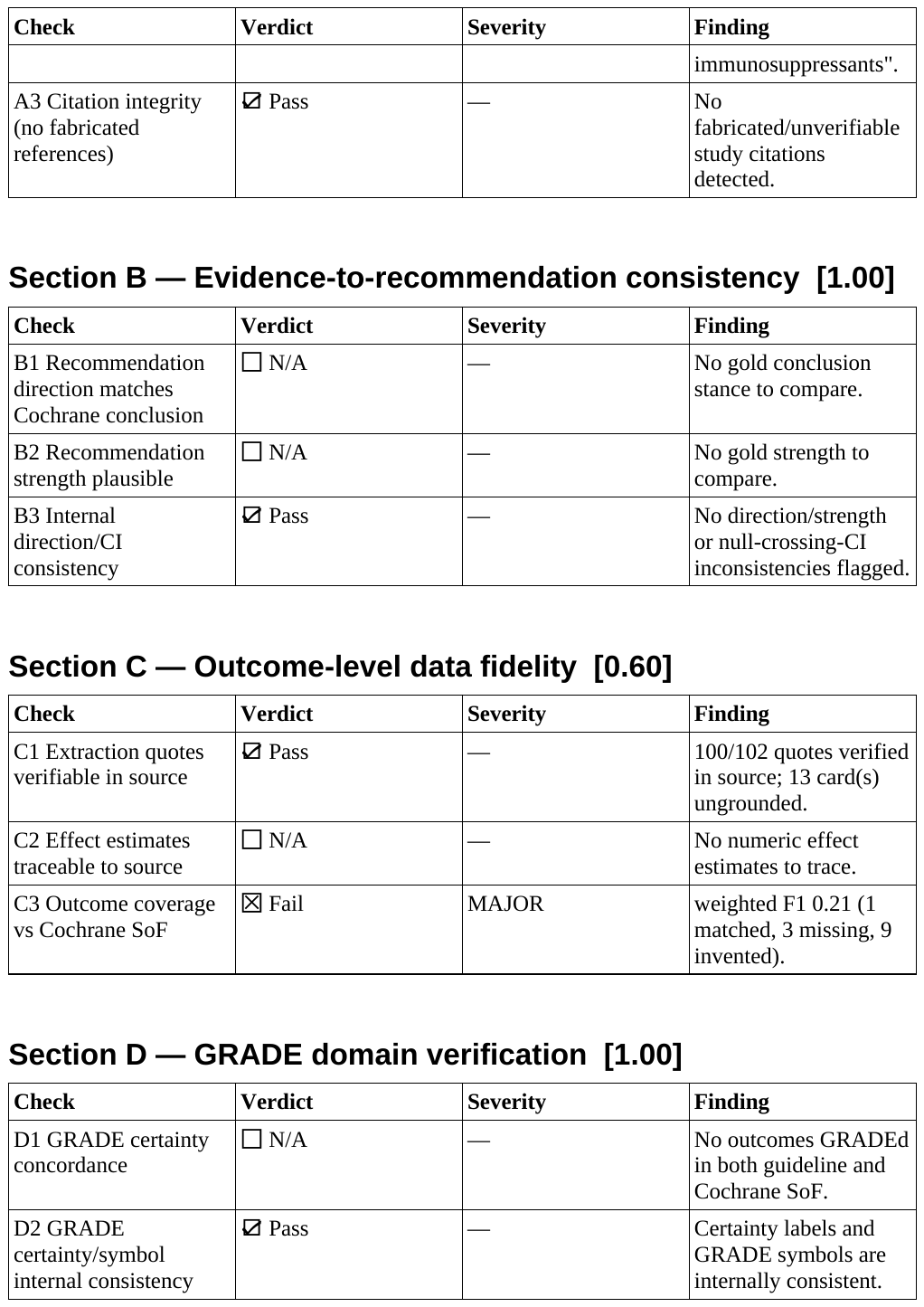}{369pt}

\end{document}